\documentclass[letterpaper,journal]{IEEEtran}
\usepackage[T1]{fontenc}
\usepackage{amsmath,amssymb,mathrsfs}
\usepackage{graphicx}
\usepackage[nocompress]{cite}
\usepackage[caption=false,font=footnotesize]{subfig}
\usepackage{float}
\usepackage{placeins}
\usepackage{algorithm}
\usepackage{algorithmic}
\usepackage{tabularx,booktabs,adjustbox}
\usepackage{xurl}
\providecommand{\doi}[1]{\url{https://doi.org/#1}}
\usepackage{microtype}
\usepackage[hidelinks]{hyperref}
\renewcommand{\doi}[1]{\href{https://doi.org/#1}{\nolinkurl{#1}}}
\newtheorem{definition}{Definition}
\AtBeginDocument{%
\setlength{\abovedisplayskip}{5pt plus 2pt minus 2pt}%
\setlength{\belowdisplayskip}{5pt plus 2pt minus 2pt}%
\setlength{\abovedisplayshortskip}{2pt plus 1pt minus 1pt}%
\setlength{\belowdisplayshortskip}{3pt plus 1pt minus 1pt}%
\setlength{\jot}{2pt}}

\begin{document}
\bstctlcite{IEEEref:BSTcontrol}
\raggedbottom
\title{GrC-SAM2: Granularity-Driven Sequential Three-Way Decisions for SAM Mask Refinement}
\author{Qiyang~Yu, Yu~Fang, Fan~Min, Xin~Wang, Yan~Chen and Xiaoqi~Pang%
\thanks{Qiyang Yu, Yu Fang, Fan Min, Xin Wang, and Yan Chen are with the School of Computer Science and Software Engineering, Southwest Petroleum University (e-mail: 202221000485@stu.swpu.edu.cn; fangyu@swpu.edu.cn). Xiaoqi Pang is with the School of Artificial Intelligence and Electronic Engineering, Sichuan Technology and Business University.}%
\thanks{Corresponding author: Yu Fang. ORCID: Qiyang Yu, \href{https://orcid.org/0009-0008-1699-662X}{0009-0008-1699-662X}; Yu Fang, \href{https://orcid.org/0000-0001-8664-4816}{0000-0001-8664-4816}.}}
\maketitle

\begin{abstract}
Initial masks from promptable foundation models, such as SAM and SAM2, often contain co-occurring false positives and false negatives despite high overall accuracy. Global re-decoders risk eroding accurate interiors, whereas thresholding static error maps cannot separate decisive local edits from ambiguities that warrant finer inspection. We propose GrC-SAM2 (Granular-Computing for SAM2), a granularity-driven sequential three-way decision framework for prompt-free mask refinement over disjoint spatial granules. Globally conditioned localization first screens region-level omission and false-alarm mass, forming a sparse initial frontier that leaves reliable regions untouched. Active granules then read a shared pre-level state, combining refinement memory with spatial--frequency cues to separate directional pixel errors along complex contours. A granule-induced risk criterion weighs edit risk against workload cost to select Accept, bidirectional Revise, or Defer, with synchronous updates preserving order invariance. Across three benchmarks spanning standard and multi-megapixel images, GrC-SAM2 improves initial masks while protecting accurate interiors from global over-editing. Risk-priced deferral yields significant gains over two-way control on high-resolution scenes, while halting low-return splitting where coarse granules already suffice. These results establish granularity-driven three-way adjudication as a lightweight, prompt-free mechanism for reconciling segmentation fidelity, edit safety, and computational cost.
\end{abstract}

\begin{IEEEkeywords}
Mask refinement, granular computing, sequential three-way decision, prompt-free segmentation, foundation segmentation models
\end{IEEEkeywords}

\section{Introduction}
\label{sec:introduction}

\begin{figure}[!t]
\centering
\includegraphics[width=\columnwidth]{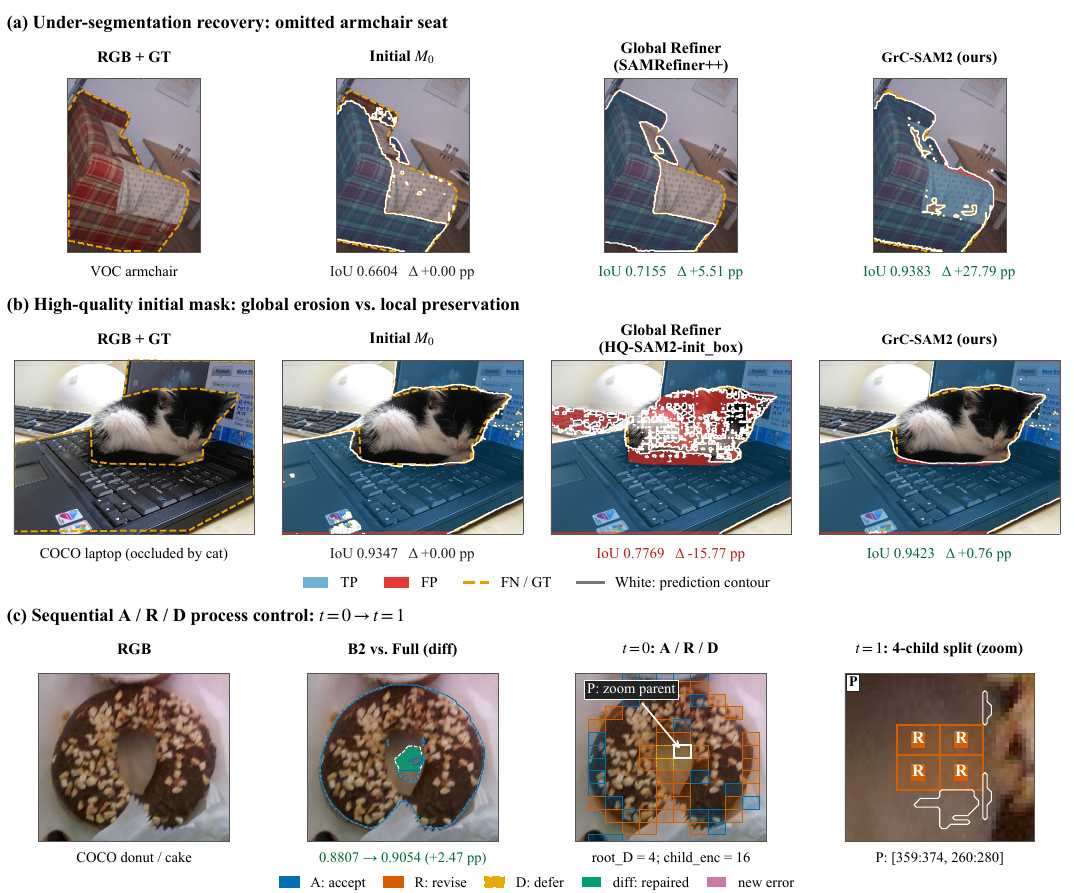}
\caption{Motivation for granular sequential refinement. (a) VOC armchair: GrC-SAM2 recovers the omitted seat, raising IoU from $0.6604$ to $0.9383$ ($+27.79$ pp); SAMRefiner++ reaches $0.7155$ ($+5.51$ pp). HQ-SAM2-init\_box reaches $0.9182$ on this case. (b) COCO laptop occluded by a cat: local refinement preserves the high-quality initial mask, improving IoU from $0.9347$ to $0.9423$ ($+0.76$ pp), whereas global HQ-SAM2-init\_box erodes it to $0.7769$ ($-15.77$ pp). Overlays show blue true positives, red false positives, amber dashed false negatives, and white prediction contours; $\Delta$IoU is relative to $M_0$. (c) A COCO donut example improves from B2 to Full through Accept (A), Revise (R), and Defer (D). The labeled parent P at $t=0$ links to its four trace-derived children at $t=1$; counters describe the full image, and differences mark repaired pixels and new errors.}
\label{fig:intro_motivation}
\end{figure}

Promptable vision foundation models, led by SAM and SAM2, have reshaped general-purpose segmentation by turning sparse visual cues, such as points and boxes, into high-quality object masks \cite{kirillov2023segmentanything,ravi2025sam2}. Yet strong zero-shot generalization does not guarantee pixel-level fidelity in demanding scenes. Under low target--background contrast, occlusion, or slender branching geometry, initial masks frequently exhibit ragged contours, disconnected parts, and localized leakage into surrounding clutter \cite{ke2023hqsam,zhang2026segfoundationlimits}. At the pixel level, these failures appear as co-occurring false positives (FP) and false negatives (FN) within the same instance, degrading both boundary precision and structural completeness. Correcting such masks automatically, by repairing localized errors while preserving accurate interiors without additional user interaction, remains a central problem in post-hoc mask refinement \cite{cheng2020cascadepsp,kirillov2020pointrend,wang2023segrefiner,lin2025samrefiner}.

What makes post-hoc correction difficult is not merely the presence of boundary noise, but the way local appearance ambiguity and fine-scale geometry interact across space. When an object shares texture or intensity statistics with its surroundings, local discriminative cues flatten out, causing the initial mask either to omit valid foreground or to bleed into adjacent background \cite{zhang2026segfoundationlimits}. Along sharp corners, thin appendages, and intricate contours, high-frequency structural details easily fall out of step with coarse global semantics, so omissions and false alarms emerge side by side within a single object \cite{ke2023hqsam,zhang2026segfoundationlimits}. Because error direction and spatial extent vary sharply from region to region, a single static error map or fixed local cutoff \cite{yu2025samref,hu2026efpnet,peiris2026segmentanytumour} faces an inherent dilemma: coarse cues suffice to locate suspect regions, they rarely separate errors ready for immediate revision from ambiguous pockets that require closer inspection. As a result, global error localization and local pixel revision remain loosely coupled, leaving refinement either overly aggressive on uncertain boundaries or blind to subtle, small-scale defects.

Fig.~\ref{fig:intro_motivation} illustrates the resulting need for selective control: GrC-SAM2 recovers the omitted VOC armchair seat ($0.6604\to0.9383$, $+27.79$ pp, versus SAMRefiner++ at $0.7155$, $+5.51$ pp) and preserves the COCO laptop occluded by a cat ($0.9347\to0.9423$, $+0.76$ pp, versus HQ-SAM2-init\_box at $0.7769$, $-15.77$ pp). Its sequential trace shows how deferred granules receive finer inspection while other regions terminate through Accept or Revise.

Much of the follow-up literature around SAM and SAM2 has focused on strengthening initial mask generation rather than post-hoc error correction. Extensions such as SEEM, HQ-SAM, Semantic-SAM, and OMG-Seg enrich prompt modalities, high-resolution feature fusion, output granularity, or multitask coverage \cite{zou2023seem,ke2023hqsam,li2024semanticsam,li2024omgseg}, steadily raising baseline segmentation quality. Still, these architectures remain optimized for prompt-conditioned forward prediction rather than diagnosing where an existing mask has failed and how each region should be revised. Recent empirical studies confirm that even targeted domain fine-tuning leaves SAM, SAM2, and HQ-SAM prone to contour distortion under low contrast and branching structures \cite{zhang2026segfoundationlimits}; therefore, upgrading the generator alone narrows, but does not close, the post-hoc refinement gap.

Existing post-hoc mask refinement methods approach this gap along two main directions, each carrying a distinct trade-off. Global refiners, including cascaded dense predictors, boundary-offset networks, diffusion-based refiners, and mask-prompted SAM adapters \cite{cheng2020cascadepsp,yuan2020segfix,wang2023segrefiner,lin2025samrefiner}, re-estimate the entire mask or broad contour bands in one sweep; while effective on coarse errors, they risk eroding accurate interiors and uniformly allocate computation regardless of local difficulty \cite{liu2022anytimedense}. A second line of work narrows edits to suspect regions selected by user clicks, auxiliary prompts, error maps, or confidence cutoffs \cite{sofiiuk2022ritm,chen2022focalclick,liu2023simpleclick,sun2024cfricl,yu2025samref,yao2025sam2refiner,hu2026efpnet,peiris2026segmentanytumour}. Yet when false positives and false negatives intertwine across wide spatial scales with uneven visual evidence, hard cutoffs force an immediate binary commitment: either edit at the current scale or leave the region untouched. Without an explicit mechanism to suspend judgment on ambiguous regions, refinement lacks a disciplined way to escalate local inspection only where coarse evidence falls short.

Granular computing and three-way decision theory provide a principled foundation for exactly this kind of staged adjudication \cite{YAO2018107,yao2009threeway,liu2020threewaybeyond}. Rather than forcing premature binary verdicts, sequential and multi-granularity three-way decision models organize observations across a coarse-to-fine hierarchy and defer uncertain cases to finer levels whenever the expected risk of immediate action outweighs the cost of acquiring higher resolution evidence \cite{yao2011sequential,yao2013sequential3wd,qian2020multigranularity,qian2022hierarchical,yang2023sequentialreview}. This paradigm has proven effective in cost-sensitive recognition \cite{li2016sequential3wd}, acquisition-aware classification \cite{fang2020granularity}, uncertainty-aware segmentation \cite{zhang2020automatic3wseg,nawsheen2026threewdbscan}, and structured mask selection \cite{cheng2025safexplainer,wang2026safsd}. Recasting mask refinement through this lens places three operational choices (retaining reliable regions, applying directional pixel edits, and deferring ambiguous pockets for finer inspection) under a single risk--cost criterion that couples decision quality directly to refinement workload.

Grounded in this granular-computing perspective, we propose \textbf{GrC-SAM2}, a granularity-driven sequential three-way decision framework for prompt-free SAM mask refinement. Starting from pre-trained foundation representations, GrC-SAM2 partitions refinement into disjoint spatial granules and couples global localization, local evidence estimation, and staged adjudication within a single coarse-to-fine loop. A globally conditioned localization module first estimates region-level omission and false-alarm mass to activate a sparse frontier of suspect granules, leaving reliable areas untouched. Within each active granule, historical refinement memory and spatial--frequency cues produce directional pixel probabilities that feed a granule-induced risk--cost criterion, deciding whether to accept the current mask, execute bidirectional (FN/FP) revision, or defer the granule to finer children. By pairing level-consistent state reads with synchronous incremental updates and straight-through gradient surrogates, GrC-SAM2 keeps intra-level decisions invariant to granule traversal order while allowing supervision to propagate across sequential levels.

Our main contributions are summarized as follows:
\begin{itemize}
	\item We describe prompt-free SAM mask refinement as a granularity-driven sequential three-way decision process over spatial granules with disjoint update supports, unifying retention, bidirectional (FN/FP) revision, and deferred finer-scale inspection under an explicit risk--cost criterion.
	\item An end-to-end refinement architecture couples globally conditioned directional localization, memory-guided spatial--frequency pixel evidence, and granule-induced three-way adjudication, supported by level-consistent synchronous updates for order invariance and a decoupled two-phase training scheme with straight-through surrogates.
	\item Extensive evaluations across benchmarks and initial-quality strata show that GrC-SAM2 improves COCO2017 accuracy with nearly half the degradation rate of the closest global re-decoder, achieves significant overlap gains over matched two-way control on high-resolution BIG, and bounds recursive splitting relative to unpriced entropy deferral.
\end{itemize}

The remainder of this paper is organized as follows.
Sections~\ref{sec:problem}--\ref{sec:method} define the problem and method; Sections~\ref{sec:setup}--\ref{sec:experiments} present the setup and results, followed by limitations and conclusions in Sections~\ref{sec:discussion}--\ref{sec:conclusion}.

\section{Problem Formulation}
\label{sec:problem}

\subsection{Task Definition and Error Structure}
\label{sec:task_error}

Let $I \in \mathbb{R}^{H \times W \times 3}$ be an input image on the pixel grid $\Omega = \{0,\dots,H-1\} \times \{0,\dots,W-1\}$, and let $M_0 \in \{0,1\}^{H \times W}$ be an initial binary mask produced by an upstream segmentation model \cite{kirillov2023segmentanything,ravi2025sam2}. Operating directly $(I, M_0)$ without extra user prompts, post-hoc refinement produces a revised mask $M_T \in \{0,1\}^{H \times W}$ over $T$ sequential levels, reducing error relative to the ground truth $M^* \in \{0,1\}^{H \times W}$ \cite{cheng2020cascadepsp,wang2023segrefiner,lin2025samrefiner}.

For any intermediate mask $M \in \{0,1\}^{H \times W}$, pixel-level errors decompose into two disjoint sets:
\begin{equation}
\begin{aligned}
\mathcal{E}_{\mathrm{FN}}(M) &= \{p \in \Omega \mid M(p)=0,\, M^*(p)=1\}, \\
\mathcal{E}_{\mathrm{FP}}(M) &= \{p \in \Omega \mid M(p)=1,\, M^*(p)=0\}.
\end{aligned}
\label{eq:error_decomp}
\end{equation}
Correcting $\mathcal{E}_{\mathrm{FN}}(M)$ adds foreground pixels from the current background, whereas correcting $\mathcal{E}_{\mathrm{FP}}(M)$ removes leaked foreground. Along thin branches, occlusions, and low-contrast contours, both error types often co-occur within the same object across wide spatial scales \cite{ke2023hqsam,zhang2026segfoundationlimits}. Locating a suspect region, therefore, does not settle how to edit it: omissions and false alarms demand directional pixel evidence, and coarse local cues frequently fail to separate clear errors from ambiguities that require finer inspection.

\subsection{Granular State Space and Sequential Evolution}
\label{sec:granular_state}

To match the refinement effort to local error scale, we organize the correction over a finite sequence of granularity levels $t \in \{0, 1, \dots, T-1\}$, progressing from coarse to fine \cite{yao2013sequential3wd,qian2020multigranularity,qian2022hierarchical}. At the level $t$, adjudication acts on an active frontier of spatial granules $\mathcal{G}_t$. The initial frontier $\mathcal{G}_0$ comprises candidate coarse regions selected for inspection, leaving pixels outside $\mathcal{G}_0$ unchanged at $M_0$.

Each granule $g \in \mathcal{G}_t$ is associated with two subsets of $\Omega$: an exclusive update support $\omega(g) \subseteq \Omega$ and a surrounding read-only observation neighborhood $\tilde{\omega}(g) \subseteq \Omega$ satisfying $\omega(g) \subseteq \tilde{\omega}(g)$. Within any level $t$, active granules have disjoint update supports, $\omega(g) \cap \omega(g') = \emptyset$ for all $g \neq g' \in \mathcal{G}_t$. Separating the observation neighborhood from the update support lets a granule draw on nearby context while confining any mask modification to $\omega(g)$.

Let $S_t = (M_t, \mathcal{H}_t)$ denote the sequential refinement state entering level $t$, pairing the current mask $M_t \in \{0,1\}^{H \times W}$ with an accumulated refinement history $\mathcal{H}_t$. Cross-level evolution obeys
\begin{equation}
\begin{aligned}
S_{t+1} &= \mathcal{T}\!\left(S_t,\, \{(a_t(g), \Delta_t(g))\}_{g \in \mathcal{G}_t}\right), \\
\mathcal{G}_{t+1} &= \bigcup_{g \in \mathcal{G}_t:\, a_t(g)=\mathsf{D}} \mathrm{Child}(g),
\end{aligned}
\label{eq:seq_transition}
\end{equation}
where $a_t(g)$ is the action assigned to $g$ (with $\mathsf{D}$ denoting deferral to finer scales, formalized in Section~\ref{sec:decision_objective}), $\Delta_t(g)$ is the local edit proposed on $\omega(g)$, and $\mathrm{Child}(g)$ denotes the finer subgranules partitioning $\omega(g)$ such that $\bigsqcup_{g' \in \mathrm{Child}(g)} \omega(g') = \omega(g)$. Every granule $g \in \mathcal{G}_t$ reads the same shared pre-level state $S_t$, making intra-level adjudication invariant to granule traversal order; all actions, edits, and historical updates produced at level $t$ are then committed synchronously into $S_{t+1}$ before level $t+1$ begins. Whenever $\mathcal{G}_t = \emptyset$, refinement terminates early with $M_\tau = M_t$ for all $\tau > t$, yielding the terminal mask $M_T$.

\subsection{Decision Space and Constrained Refinement Objective}
\label{sec:decision_objective}

At the level $t$, each active granule $g \in \mathcal{G}_t$ selects an action $a_t(g)$ from the three-way decision space $\mathcal{U} = \{\mathsf{A}, \mathsf{R}, \mathsf{D}\}$ \cite{yao2009threeway,YAO2018107,suo2024threewayreview}. Accept ($\mathsf{A}$) retains the current assignment of $M_t$ on $\omega(g)$ ($\Delta_t(g) = 0$) and terminates $g$; Revise ($\mathsf{R}$) rejects the erroneous local assignment by applying a directional pixel edit $\Delta_t(g)$ strictly within $\omega(g)$ (capable of both adding foreground on background pixels and removing leaked foreground) and terminates $g$; Defer ($\mathsf{D}$) withholds modification at level $t$ ($\Delta_t(g) = 0$) and expands $g$ into $\mathrm{Child}(g)$ for finer-scale adjudication at level $t+1$. Feasibility restricts $a_t(g)$ to a state-dependent subset $\mathcal{F}_t(g) \subseteq \mathcal{U}$: $\mathsf{A}$ is always feasible, $\mathsf{R}$ is feasible when a non-zero local edit is proposed within $\omega(g)$, and $\mathsf{D}$ is feasible at non-terminal levels ($t < T-1$).

Further refinement reduces local ambiguity only at the cost of additional computation \cite{yao2011sequential,fang2020granularity,liu2022anytimedense}. Let $\pi$ denote a level-consistent sequential policy mapping $(g, S_t)$ to a feasible action $a_t(g) \in \mathcal{F}_t(g)$ and, when $a_t(g)=\mathsf{R}$, its bounded edit $\Delta_t(g)$. Post-hoc granular refinement can be characterized by the constrained trade-off balancing terminal segmentation error against cumulative refinement cost:
\begin{equation}
\begin{aligned}
\min_{\pi} \quad & \mathcal{L}(M_T, M^*) + \beta\, \mathcal{C}(\pi) \\
\text{s.t.} \quad & a_t(g) \in \mathcal{F}_t(g), \\
& \operatorname{supp}(\Delta_t(g)) \subseteq \omega(g), \\
& S_{t+1} = \mathcal{T}\!\left(S_t,\, \{(a_t(g), \Delta_t(g))\}_{g \in \mathcal{G}_t}\right), \\
& \forall g \in \mathcal{G}_t,\quad t \in \{0,\dots,T-1\},
\end{aligned}
\label{eq:problem_objective}
\end{equation}
where $\mathcal{L}(M_T, M^*)$ measures terminal segmentation discrepancy across omissions and false alarms, $\mathcal{C}(\pi)$ aggregates the incremental computational cost of deferred expansions, and $\beta > 0$ weights the accuracy--cost trade-off. Realizing a feasible sequential policy under these constraints decomposes into four coupled operations: candidate localization to form $\mathcal{G}_0$, directional pixel evidence estimation, cost-sensitive three-way adjudication, and history-preserving state updates, which Section~\ref{sec:method} instantiates in GrC-SAM2.

\section{Methodology}
\label{sec:method}

GrC-SAM2 instantiates the constrained sequential refinement problem in Section~\ref{sec:problem} atop a pretrained foundation segmentation backbone \cite{ravi2025sam2}. Turning the abstract objective in Eq.~\eqref{eq:problem_objective} into a tractable refinement loop raises three coupled requirements: screening out clean regions before incurring dense pixel-level computation, estimating directional pixel errors from both settled repairs and fine spatial--frequency geometry, and executing separate three-way decisions with synchronous updates while keeping the pipeline trainable end-to-end. Starting from shared global visual features $F_G$, fine local features $F_L$, and an initial base memory $B_{\mathrm{raw}}$ extracted from $(I, M_0)$, GrC-SAM2 resolves these requirements through a closed coarse-to-fine control loop: globally conditioned localization forms a sparse initial frontier, and a level-consistent three-way controller progressively adjudicates active granules across scales until no deferred regions remain.

\subsection{Sequential Three-way Mask Refinement Framework}
\label{sec:overview}

\begin{figure*}[!t]
	\centering
	\includegraphics[width=\textwidth]{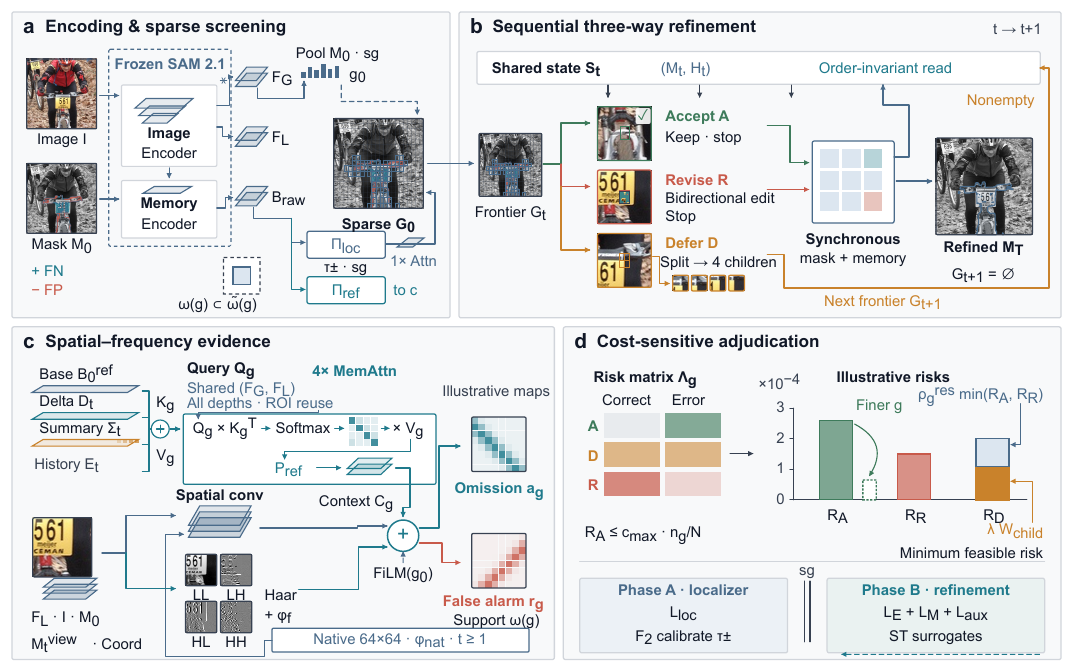}
	\caption{Overview of GrC-SAM2. Built upon pretrained visual and memory representations, GrC-SAM2 first performs globally conditioned localization to screen suspect coarse regions into an initial frontier $\mathcal{G}_0$. Across coarse-to-fine granularity levels $t \in \{0,\dots,T-1\}$, active granules read the shared pre-level state $S_t$, infer memory-guided spatial--frequency directional evidence $e_g=(a_g,r_g)$, and select Accept ($\mathsf{A}$), bidirectional Revise ($\mathsf{R}$), or Defer ($\mathsf{D}$) via residual-risk-aware deferral ($\rho_g^{\mathrm{res}}$) and cost-sensitive risk minimization. All depths reuse full-image $(F_G,F_L)$; a separate native-resolution child detail residual enters local spatial evidence. Committed edits and refinement memory are updated synchronously into $S_{t+1}$, while deferred granules expand into $\mathcal{G}_{t+1}$.}
	\label{fig:framework}
\end{figure*}

Fig.~\ref{fig:framework} depicts the complete inference loop of GrC-SAM2. To ground iterative mask editing in pixel-level geometry while keeping concurrent regional updates spatially nonoverlapping, the image domain $\Omega$ is structured as a hierarchy of spatial granules whose update domain and contextual neighborhood are explicitly separated.

\begin{definition}[Spatial Granule]
\label{def:granule}
At the granularity level $t \in \{0, \dots, T-1\}$, a spatial granule is the tuple $g = (t, \omega(g), \tilde{\omega}(g))$, where $\omega(g) \subseteq \Omega$ is its exclusive spatial support for mask updates and $\tilde{\omega}(g) \subseteq \Omega$ is an enclosing contextual neighborhood satisfying $\omega(g) \subseteq \tilde{\omega}(g)$. Root granules at $t=0$ form a disjoint partition of the image domain, $\bigsqcup_{g \in \mathcal{G}_{\mathrm{root}}} \omega(g) = \Omega$, and any nonterminal granule ($t < T-1$) subdivides into four finer descendants $\mathrm{Child}(g)$ satisfying $\bigsqcup_{g' \in \mathrm{Child}(g)} \omega(g') = \omega(g)$.
\end{definition}

Granules are indexed on a regular work grid of side $G_{\mathrm{grid}}$, where a cell $[y_g, y_g+s_g) \times [x_g, x_g+s_g)$ of side $s_g = s_0 / 2^t$ maps onto image coordinates via a half-open ceiling projection,
\begin{equation}
\begin{aligned}
\omega(g) ={}& \left[\left\lceil\frac{y_g H}{G_{\mathrm{grid}}}\right\rceil,
\left\lceil\frac{(y_g+s_g)H}{G_{\mathrm{grid}}}\right\rceil\right)\\
&{}\times\left[\left\lceil\frac{x_g W}{G_{\mathrm{grid}}}\right\rceil,
\left\lceil\frac{(x_g+s_g)W}{G_{\mathrm{grid}}}\right\rceil\right),
\end{aligned}
\label{eq:native_owner}
\end{equation}
Preserving exact disjointness on arbitrary aspect ratios without omitting boundary pixels. Cross-resolution feature lookups align pixel centers with latent feature grids through a unified bilinear interpolation operator $\mathscr{S}(X; B, \Gamma)$.

Rather than passing all root granules in $\mathcal{G}_{\mathrm{root}}$ for fine-scale refinement, GrC-SAM2 first estimates root-level omission and false-alarm error masses (Section~\ref{sec:localization}) to form a sparse initial frontier $\mathcal{G}_0 \subseteq \mathcal{G}_{\mathrm{root}}$, leaving pixels outside $\mathcal{G}_0$ unchanged at $M_0$. Within the sequential loop, each level $t$ operates on an active frontier $\mathcal{G}_t$ conditioned on a shared pre-level state combining the current mask and prior refinement history. From this state, every active granule estimates pixel-level evidence indicating whether the current background pixels should be added to the foreground or the current foreground pixels should be removed.

\begin{definition}[State and Directional Evidence]
\label{def:state_evidence}
Entering level $t$, the shared pre-level state is $S_t = (M_t, \mathcal{H}_t)$, pairing the current binary mask $M_t \in \{0,1\}^{H \times W}$ with a structured refinement memory $\mathcal{H}_t = (\mathcal{D}_t, \Sigma_t, \mathcal{E}_t)$ comprising region-level repair representations $\mathcal{D}_t$, a global area-weighted summary $\Sigma_t$, and a decision history $\mathcal{E}_t$. Conditioned on $S_t$ and its neighborhood $\tilde{\omega}(g)$, each granule $g \in \mathcal{G}_t$ infers a directional evidence pair $e_g = (a_g, r_g)$ over $\omega(g)$:
\begin{equation}
\begin{aligned}
a_g(p) &= P\!\left(M^*(p)=1 \;\middle|\; M_t(p)=0,\, S_t,\, \tilde{\omega}(g)\right), \\
r_g(p) &= P\!\left(M^*(p)=0 \;\middle|\; M_t(p)=1,\, S_t,\, \tilde{\omega}(g)\right).
\end{aligned}
\label{eq:cond_evidence}
\end{equation}
\end{definition}

For any pixel $p \in \omega(g)$, the current binary mask $M_t(p)$ selects which component of $e_g$ governs its local reliability, yielding the unified pixel error probability
\begin{equation}
\rho_g(p) = \left(1 - M_t(p)\right) a_g(p) + M_t(p)\, r_g(p).
\label{eq:pixel_err_prob}
\end{equation}

Converting $\rho_g(p)$ directly into mask edits, however, ignores both the risk of overwriting correct pixels under weak evidence and the computational cost of finer inspection. Therefore, GrC-SAM2 maps $(M_t, e_g)$ through a cost-sensitive three-way risk criterion that places retention, bidirectional revision, and deferred refinement on a common decision scale.

\begin{definition}[Cost-Sensitive Decision]
\label{def:threeway_rule}
Given $S_t$ and local evidence $e_g$ from Definition~\ref{def:state_evidence}, each feasible action $a \in \mathcal{F}_t(g) \subseteq \{\mathsf{A}, \mathsf{R}, \mathsf{D}\}$ incurs a conditional risk $R(a \mid g, S_t)$ weighing pixel-level retention risk, edit-damage risk, and child-expansion workload. The distinct decision of the granule $g$ is
\begin{equation}
a_t^*(g) = \operatorname{TieBreak}_{\mathsf{A}\succ\mathsf{R}\succ\mathsf{D}}\!\left(\arg\min_{a \in \mathcal{F}_t(g)} R(a \mid g, S_t)\right),
\label{eq:decision_rule}
\end{equation}
which resolves equal-risk ties in favor of lower overhead actions and induces a local mask increment $\Delta_t(g)$ supported strictly within $\omega(g)$, with $\Delta_t(g) = 0$ whenever $a_t^*(g) \in \{\mathsf{A}, \mathsf{D}\}$.
\end{definition}

Because every granule $g \in \mathcal{G}_t$ evaluates $e_g$ and $a_t^*(g)$ against the same shared pre-level state $S_t$, intra-level decisions are invariant to granule traversal order. By Definition~\ref{def:granule}, the supports $\{\omega(g)\}_{g \in \mathcal{G}_t}$ are pairwise disjoint, so all local increments $\{\Delta_t(g)\}_{g \in \mathcal{G}_t}$ combine additively without spatial overlap. Accepted and revised granules terminate once their decisions are recorded, whereas deferred granules pass unresolved regions to their finer descendants for the next level.

\begin{definition}[Sequential State Transition]
\label{def:transition}
Driven by the decisions $\{a_t^*(g)\}_{g \in \mathcal{G}_t}$ and local increments $\{\Delta_t(g)\}_{g \in \mathcal{G}_t}$ from Definition~\ref{def:threeway_rule}, the active frontier evolves across levels as
\begin{equation}
\begin{gathered}
\mathcal{G}_{t+1} = \biguplus_{g \in \mathcal{G}_t} \Phi\!\left(g, a_t^*(g)\right), \\
\Phi\!\left(g, a_t^*(g)\right) =
\begin{cases}
\emptyset, & a_t^*(g) \in \{\mathsf{A}, \mathsf{R}\}, \\
\mathrm{Child}(g), & a_t^*(g) = \mathsf{D},
\end{cases}
\end{gathered}
\label{eq:frontier_recurrence}
\end{equation}
and the sequential state transitions synchronously to $S_{t+1} = (M_{t+1}, \mathcal{H}_{t+1})$ via
\begin{equation}
\begin{aligned}
M_{t+1} &= M_t + \sum_{g \in \mathcal{G}_t} \Delta_t(g), \\
\mathcal{H}_{t+1} &= \mathcal{U}_{\mathrm{mem}}\!\Big(\mathcal{H}_t,\, M_{t+1},\\
&\qquad\{e_g, a_t^*(g), \Delta_t(g)\}_{g \in \mathcal{G}_t}\Big).
\end{aligned}
\label{eq:state_evolution}
\end{equation}

\end{definition}

The recurrence in Eqs.~\eqref{eq:frontier_recurrence} and~\eqref{eq:state_evolution} returns to Definition~\ref{def:state_evidence} at level $t+1$ and terminates at most $T$ levels once $\mathcal{G}_{t+1} = \emptyset$, yielding the refined mask $M_T$. The remaining subsections instantiate each link in this chain: Section~\ref{sec:localization} constructs globally conditioned localization to screen $\mathcal{G}_0$; Section~\ref{sec:evidence} synthesizes memory-guided spatial--frequency evidence $e_g$; Section~\ref{sec:adjudication} derives the risk functional $R(a \mid g, S_t)$ and the memory update $\mathcal{U}_{\mathrm{mem}}$; and Section~\ref{sec:optimization} makes decoupled two-phase training with surrogate gradients.

\subsection{Globally Conditioned Directional Error Localization}
\label{sec:localization}

The loop in Section~\ref{sec:overview} starts from a sparse frontier $\mathcal{G}_0$, which must be selected before any pixel-level evidence exists. For a root granule $g_i \in \mathcal{G}_{\mathrm{root}}$, screening requires estimating both the fraction and direction of error within $\omega(g_i)$, captured by the omission and false-alarm densities
\begin{equation}
\begin{aligned}
q_i^{+} &= \frac{|\mathcal{E}_{\mathrm{FN}}(M_0) \cap \omega(g_i)|}{|\omega(g_i)|}, \\
q_i^{-} &= \frac{|\mathcal{E}_{\mathrm{FP}}(M_0) \cap \omega(g_i)|}{|\omega(g_i)|}.
\end{aligned}
\label{eq:error_density}
\end{equation}
A root with one stray boundary pixel and a root missing an entire branch lie at opposite ends of $[0,1]$, yet binary error-presence classification assigns both the same positive target. Screening is therefore posed as regression of $q_i^{\xi}$, $\xi \in \{+,-\}$. With $\hat{q}_i^{\xi} = \sigma(\ell_i^{\xi})$ and soft targets $q_i^{\xi}$,
\begin{equation}
\begin{aligned}
\mathcal{L}_{\mathrm{loc}} ={}& -\frac{1}{2|\mathcal{G}_{\mathrm{root}}|}\sum_{\xi \in \{+,-\}}\sum_i
\Big[q_i^{\xi}\log \hat{q}_i^{\xi}\\
&\quad +(1-q_i^{\xi})\log\big(1-\hat{q}_i^{\xi}\big)\Big],\\
\frac{\partial \mathcal{L}_{\mathrm{loc}}}{\partial \ell_i^{\xi}}
={}& \frac{\hat{q}_i^{\xi}-q_i^{\xi}}{2|\mathcal{G}_{\mathrm{root}}|}.
\end{aligned}
\label{eq:loc_loss}
\end{equation}
For fixed $q$, the cross-entropy $p \mapsto -q\log p-(1-q)\log(1-p)$ attains its unique minimum at $p=q$, so the population-optimal prediction matches the true error fraction of $\omega(g_i)$ rather than saturating toward $0$ or $1$.

Densities alone are not comparable across roots because the support areas $|\omega(g_i)|$ in Supplementary Eq.~\eqref{eq:native_owner} vary on nonsquare images. Refinement effort scales with the number of erroneous pixels, which for error direction $\xi$ is estimated by the image-normalized error mass
\begin{equation}
\begin{aligned}
s_i^{\xi} &= \operatorname{sg}\!\big(\hat{q}_i^{\xi}\big)\,\frac{|\omega(g_i)|}{|\Omega|}, \\
\mathcal{G}_0 &= \big\{g_i \in \mathcal{G}_{\mathrm{root}}\;\big|\;
s_i^{+}\ge\tau_+\;\lor\;s_i^{-}\ge\tau_-\big\},
\end{aligned}
\label{eq:sparse_router}
\end{equation}
where $\operatorname{sg}(\cdot)$ stops gradients across the distinct selection. Taking the union over both error directions without a top-$K$ cap adapts $|\mathcal{G}_0|$ to the error content of each image, returning $M_0$ directly whenever $\mathcal{G}_0=\emptyset$.

The two screening errors are asymmetric: a clean root admitted into $\mathcal{G}_0$ can still terminate as $\mathsf{A}$ at modest compute cost, whereas an omitted error outside $\mathcal{G}_0$ cannot be recovered at later levels. Threshold selection should therefore prioritize recall of error mass. On a calibration set, let $E_{\mathrm{sel}}(\tau)$ denote the pooled error mass within selected roots, $A_{\mathrm{sel}}(\tau)$ their pooled area, and $E_{\mathrm{tot}}$ the total error mass, with $\mathrm{Prec}=E_{\mathrm{sel}}/A_{\mathrm{sel}}$ and $\mathrm{Rec}=E_{\mathrm{sel}}/E_{\mathrm{tot}}$. Each direction-specific threshold is calibrated via
\begin{equation}
\begin{aligned}
F_2(\tau) &= \frac{5\,\mathrm{Prec}\cdot\mathrm{Rec}}{4\,\mathrm{Prec}+\mathrm{Rec}} \\
&= \frac{5\,E_{\mathrm{sel}}(\tau)}{4E_{\mathrm{tot}} + A_{\mathrm{sel}}(\tau)}, \\
\tau_{\xi} &= \arg\max_{\tau} F_2(\tau),
\end{aligned}
\label{eq:thr_cal}
\end{equation}
for $\xi \in \{+,-\}$.

Predicting $q_i^{\xi}$ from an isolated root is unreliable under low foreground--background contrast, so each root is conditioned on a fixed instance reference pooled over the initial foreground,
\begin{equation}
\mathbf{g}_0 = \operatorname{sg}\!\left(\frac{\sum_{u,v}\bar{M}_0(u,v)\,F_G(:,u,v)}{\sum_{u,v}\bar{M}_0(u,v)}\right),
\label{eq:global_ref}
\end{equation}
where $\bar{M}_0$ is $M_0$ area-pooled to the grid of $F_G$, remaining fixed across all refinement levels. Each root then combines layout-preserving local descriptors, $\mathbf g_0$, and regional context from one frozen memory-attention layer via bounded FiLM modulation and directional residual heads, using dedicated localization projections that keep the calibrated score distribution separate from refinement updates. Supplementary Section~\ref{sec:supp_derivations}, Eqs.~\eqref{eq:loc_features}--\eqref{eq:loc_logits}, gives the full construction.

\subsection{Memory-Guided Spatial--Frequency Directional Evidence}
\label{sec:evidence}

Coarse localization in Section~\ref{sec:localization} estimates how much of each root is erroneous, but neither identifies which individual pixels to flip nor reflects repairs committed during refinement. Supplementary Definition~\ref{def:state_evidence} requires pixel-wise conditional error probabilities over $\omega(g)$ given the current mask, neighboring repairs, and target identity. Two challenges arise: a granule at level $t+1$ borders regions already revised at level $t$, so image features alone overlook settled context; meanwhile, errors surviving coarse screening concentrate along thin branches and low-contrast contours, where standard spatial aggregation attenuates fine detail.

Refinement memory combines support-masked local repairs, an area-weighted global summary $\Sigma_t$ (Supplementary Eq.~\eqref{eq:summary}), initial base memory $B_0^{\mathrm{ref}}=\Pi_{\mathrm{ref}}(B_{\mathrm{raw}})$, and the latest intersecting decision metadata $\mathbf{h}_{g,t}$ summed on a single query grid $\Gamma_g$:
\begin{equation}
\begin{aligned}
K_g ={}& \mathscr{S}\big(B_0^{\mathrm{ref}};\Gamma_g\big)\\
&{}+\sum_{j:\,\omega_j\cap W_g\neq\emptyset}\mathscr{W}\big(\mathbf{m}_j;\omega_j,\Gamma_g\big)\\
&{}+\sigma(\alpha_\Sigma)\,\mathscr{S}\big(\Sigma_t;\Gamma_g\big)
+\operatorname{Meta}(\mathbf{h}_{g,t}),
\end{aligned}
\label{eq:mem_read}
\end{equation}
where $\sigma(\alpha_\Sigma)$ gates the global summary. Additive fusion retains native query--memory geometry; four frozen memory-attention layers and a trainable projection produce context $C_g=\mathcal{P}_{\mathrm{ref}}\big(\operatorname{MemAttn}^{(4)}(Q_g,K_g)\big)$ \cite{ravi2025sam2}. Every depth reuses the single full-image $(F_G,F_L)$, while learnable repair features and a differentiable binary-mask view $M_t^{\mathrm{view}}$ transmit downstream gradients to earlier revisions.

To counter spatial smoothing along thin structures, granule $g$ samples the local observation stack over $\tilde{\omega}(g)$,
\begin{equation}
\mathbf{X}_g^{\mathrm{obs}} = \big[\underbrace{\mathscr{S}(F_L^{(g)});\ \mathscr{S}(I);\ M_t^{\mathrm{view}};\ \mathscr{S}(M_0)}_{\mathbf{X}_g^{\mathrm{vis}}};\ \mathrm{Coord}_g\big],
\label{eq:obs_stack}
\end{equation}
Alongside a spatial convolutional branch producing $V_g^{\mathrm{sp}}$, a parallel frequency branch applies a fixed orthogonal 2D Haar transform to each $2\times2$ block $\big[\begin{smallmatrix}a&b\\c&d\end{smallmatrix}\big]$ of $\mathbf{X}_g^{\mathrm{vis}}$,
\begin{equation}
\begin{aligned}
\mathrm{LL}&=\tfrac12(a+b+c+d), & \mathrm{LH}&=\tfrac12(a-b+c-d),\\
\mathrm{HL}&=\tfrac12(a+b-c-d), & \mathrm{HH}&=\tfrac12(a-b-c+d),
\end{aligned}
\label{eq:haar}
\end{equation}
whose detail bands vanish on uniform interiors and isolate structural transitions before learned encoding into $V_g^{\mathrm{fr}}=\operatorname{PW}\big(\operatorname{Resize}(\phi_f(\mathrm{Haar}(\mathbf{X}_g^{\mathrm{vis}})))\big)$. For a child $c$ at depth $t\geq1$, $\mathscr C_{64}$ extracts a native-resolution $64\times64$ RGB/mask crop around $\tilde\omega(c)$ to inject a depth-conditioned local residual without backbone re-encoding:
\begin{equation}
\begin{aligned}
X_c^{\mathrm{nat}}&=\mathscr C_{64}\big([I,M_t,M_0];\tilde\omega(c)\big),\\
D_c&=\phi_{\mathrm{nat}}(X_c^{\mathrm{nat}}),\\
V_c^{\mathrm{sp}}&=\phi_{\mathrm{sp}}(\mathbf X_c^{\mathrm{obs}})
+E_t+P_0(D_c),
\end{aligned}
\label{eq:native_child}
\end{equation}
where $E_t$ and $P_0$ are zero-initialized so that parent spatial evidence is preserved at start.

The spatial, frequency, and memory-context streams are fused and conditioned on the fixed instance reference $\mathbf{g}_0$ of Eq.~\eqref{eq:global_ref}:
\begin{equation}
\begin{aligned}
V_g &= V_g^{\mathrm{sp}}+V_g^{\mathrm{fr}}+\mathscr{S}(C_g;\Gamma_{\tilde{\omega}(g)}),\\
F_g &= V_g+\sigma(\eta)\big(\widetilde V_g-V_g\big),
\end{aligned}
\label{eq:evidence_fuse}
\end{equation}
where $\widetilde{V}_g=(1+\tanh\gamma_{\mathrm{ev}}(\mathbf{g}_0))\odot V_g+\beta_{\mathrm{ev}}(\mathbf{g}_0)$ and $\sigma(\eta)$ gates instance modulation. Separate addition and removal heads predict logit maps $z_g^{+}=\mathrm{Head}_{+}^{\mathrm{ev}}(F_g)$ and $z_g^{-}=\mathrm{Head}_{-}^{\mathrm{ev}}(F_g)$, which are interpolated onto the pixels of $\omega(g)$ prior to the sigmoid:
\begin{equation}
\begin{aligned}
a_g(p)&=\sigma\big(\mathscr{S}(z_g^{+};\tilde{\omega}(g),p)\big),\\
r_g(p)&=\sigma\big(\mathscr{S}(z_g^{-};\tilde{\omega}(g),p)\big),\quad p\in\omega(g).
\end{aligned}
\label{eq:evidence_prob}
\end{equation}

For descendant granules, both directional heads predict residuals anchored to the spatially aligned parent logit map $L^\xi$ ($\xi\in\{+,-\}$), chained recursively across depth:
\begin{equation}
\begin{aligned}
L_c^{\xi,(1)}&=L_{\mathrm{parent}}^\xi\big|_{\omega(c)}+\Delta L_c^{\xi,(1)},\\
L_c^{\xi,(t)}&=L_{\operatorname{pa}(c)}^{\xi,(t-1)}\big|_{\omega(c)}
+\Delta L_c^{\xi,(t)}.
\end{aligned}
\label{eq:parent_anchor}
\end{equation}
Zero-initialized residual heads yield $\Delta L_c^\xi=0$ at initialization, preserving exact parent continuity for both addition and removal before the sigmoid in Eq.~\eqref{eq:evidence_prob}.

Sampling logits before the sigmoid preserves linearity in logit space, since $\sigma(\mathscr{S}(z))\neq\mathscr{S}(\sigma(z))$ in general, and aligns directly with the logistic loss below.

To ground $(a_g, r_g)$ as the conditional probabilities of Supplementary Definition~\ref{def:state_evidence}, each direction is supervised strictly on its valid mask support—background pixels for omissions and foreground pixels for false alarms:
\begin{equation}
\begin{aligned}
\mathcal P_g^+&=\{p\in\omega(g):M_t(p)=0\},& y_g^+&=M^*,\\
\mathcal P_g^-&=\{p\in\omega(g):M_t(p)=1\},& y_g^-&=1-M^*,
\end{aligned}
\label{eq:evidence_support}
\end{equation}
\begin{equation}
\begin{aligned}
\mathcal{L}_E^{\xi}&=\frac{\sum_g\sum_{p\in\mathcal{P}_g^{\xi}}\operatorname{BCE}\big(z_g^{\xi}(p),y_g^{\xi}(p)\big)}{\sum_g|\mathcal{P}_g^{\xi}|},\\
\mathcal L_E&=\tfrac12\big(\mathcal L_E^++\mathcal L_E^-\big),
\end{aligned}
\label{eq:evidence_loss}
\end{equation}
yielding $\partial\mathcal{L}_E/\partial z_g^{\xi}(p)=(\sigma(z_g^{\xi}(p))-y_g^{\xi}(p))/(2\sum_g|\mathcal{P}_g^{\xi}|)$. Because the population minimizer of logistic loss is the conditional expectation of its binary target, $\mathcal{L}_E$ aligns the Bayes-optimal estimators of $a_g$ and $r_g$ with $P(M^*=1\mid M_t=0,\cdot)$ and $P(M^*=0\mid M_t=1,\cdot)$ in Supplementary Eq.~\eqref{eq:cond_evidence} without requiring action-level annotations.

\subsection{Cost-Sensitive Adjudication and Synchronous Updates}
\label{sec:adjudication}

Supplementary Definition~\ref{def:threeway_rule} leaves the risk functional $R(a\mid g,S_t)$ to be specified; for brevity, we write $R_a(g)\equiv R(a\mid g,S_t)$ for $a\in\{\mathsf{A},\mathsf{R},\mathsf{D}\}$. Turning pixel probabilities $(a_g,r_g)$ into a process decision requires determining which pixels warrant flipping, comparing local revision against retention, and pricing deferral to finer scales—all derived from the unified pixel error probability $\rho_g(p)$ in Eq.~\eqref{eq:pixel_err_prob}.

Let $c_{\mathrm{FN}},c_{\mathrm{FP}}>0$ denote the unit costs of an omitted and a leaked pixel. For a pixel with current label $m=M_t(p)$, retaining the label incurs cost when it is wrong whereas flipping incurs cost when it is right, giving the expected pixel costs
\begin{equation}
\begin{aligned}
u_g(p) &= \rho_g(p)\,c^{\mathrm{keep}}(m),\\
c^{\mathrm{keep}}(m) &= (1-m)c_{\mathrm{FN}}+mc_{\mathrm{FP}},\\
v_g(p) &= \big(1-\rho_g(p)\big)c^{\mathrm{flip}}(m),\\
c^{\mathrm{flip}}(m) &= (1-m)c_{\mathrm{FP}}+mc_{\mathrm{FN}}.
\end{aligned}
\label{eq:pixel_cost}
\end{equation}
A pixel is flipped only when doing so lowers expected cost beyond a margin $\delta_{\mathrm{risk}} \ge 0$,
\begin{equation}
\begin{gathered}
b_g(p)=\mathbf1\big[u_g(p)>v_g(p)+\delta_{\mathrm{risk}}\big]\\
\iff \rho_g(p)>\frac{c^{\mathrm{flip}}(m)+\delta_{\mathrm{risk}}}{c^{\mathrm{keep}}(m)+c^{\mathrm{flip}}(m)},
\end{gathered}
\label{eq:flip}
\end{equation}
so the edit threshold adapts naturally to asymmetric error costs. Aggregating over $\omega(g)$ and normalizing by $N=|\Omega|$ places granules of different sizes on one image-level scale. Retaining the granule keeps all pixels, whereas revising flips exactly those with $b_g(p)=1$:
\begin{equation}
\begin{aligned}
R_{\mathsf A}(g)&=\frac1N\sum_{p\in\omega(g)}u_g(p),\\
R_{\mathsf R}(g)&=\frac1N\sum_{p\in\omega(g)}\Big[b_g(p)v_g(p)\\
&\hspace{5em}+\big(1-b_g(p)\big)u_g(p)\Big].
\end{aligned}
\label{eq:risk_AR}
\end{equation}
Their difference $R_{\mathsf{A}}(g)-R_{\mathsf{R}}(g)=\frac1N\sum_{p\in\omega(g)}b_g(p)\big(u_g(p)-v_g(p)\big)\ge0$ ensures that every feasible revision strictly lowers or preserves expected local risk relative to acceptance.

Deferral leaves $M_t$ unchanged while querying finer-scale evidence, so its expected risk combines the predicted fraction of terminal risk remaining after refinement with the compute cost of expanding four children:
\begin{equation}
\begin{aligned}
R_{\mathsf D}(g)&=\rho_g^{\mathrm{res}}\min\{R_{\mathsf A}(g),R_{\mathsf R}(g)\}
+\lambda W_{\mathrm{child}}(g),\\
W_{\mathrm{child}}(g)&=4[w_{\mathrm{enc}}(t+1)+w_{\mathrm{ev}}(t+1)],
\end{aligned}
\label{eq:risk_D}
\end{equation}
where $\rho_g^{\mathrm{res}}=\sigma(h_\rho(F_g))\in(0,1)$ is a lightweight residual-risk predictor and the workload terms place child encoding and local evidence evaluation on the image-level risk scale of Eq.~\eqref{eq:risk_AR}. Deferral is selected only when the expected risk reduction exceeds the workload price, without any shared quota coupling distinct regions. During training, $h_\rho$ is supervised against the stopped empirical loss ratio on matched supports:
\begin{equation}
\begin{aligned}
\rho_g^{\mathrm{res},*}&=\operatorname{sg}\!\left[\operatorname{clip}\!\left(
\frac{\ell_{\mathrm{child}}}{\ell_{\mathrm{parent}}+\varepsilon},0,1\right)\right],\\
\mathcal L_\rho&=\operatorname{SmoothL1}(\rho_g^{\mathrm{res}},\rho_g^{\mathrm{res},*}),
\end{aligned}
\label{eq:rho_supervision}
\end{equation}
where $\operatorname{sg}(\cdot)$ prevents optimization through the parent denominator and $\ell_{\mathrm{child}},\ell_{\mathrm{parent}}$ denote the empirical directional losses over the same regional support. At inference, $h_\rho$ relies solely on image and refinement evidence.

Algebraically, these three quantities are exact conditional risks of classical three-way decision theory under a granule-induced loss matrix. Let the state of nature $\zeta\in\{\mathrm{C},\mathrm{E}\}$ indicate whether the current regional assignment is correct or erroneous, with $P(\mathrm{E}\mid g)=\bar{\rho}_g=\frac1{n_g}\sum_{p\in\omega(g)}\rho_g(p)$ and $n_g=|\omega(g)|$. Then
\begin{equation}
\Lambda_g=\begin{bmatrix}
0 & \lambda_{\mathsf{A},\mathrm{E}}\\
R_{\mathsf{D}}(g) & R_{\mathsf{D}}(g)\\
\lambda_{\mathsf{R},\mathrm{C}} & \lambda_{\mathsf{R},\mathrm{E}}
\end{bmatrix},
\qquad
\Lambda_g\begin{bmatrix}1-\bar{\rho}_g\\ \bar{\rho}_g\end{bmatrix}=
\begin{bmatrix}R_{\mathsf{A}}(g)\\ R_{\mathsf{D}}(g)\\ R_{\mathsf{R}}(g)\end{bmatrix},
\label{eq:risk_matrix}
\end{equation}
with rows ordered $(\mathsf{A},\mathsf{D},\mathsf{R})$; closed-form entries for non-degenerate denominators are given in Supplementary Section~\ref{sec:supp_derivations}, Eq.~\eqref{eq:risk_matrix_entries}.

Rather than relying on a fixed, hand-crafted loss table shared across all regions, $\Lambda_g$ is dynamically induced by local pixel costs and refinement workload.

Two structural properties follow directly. Since $u_g(p)\le c_{\max}=\max(c_{\mathrm{FN}},c_{\mathrm{FP}})$,
\begin{equation}
0\le R_{\mathsf{R}}(g)\le R_{\mathsf{A}}(g)\le c_{\max}\frac{n_g}{N},
\label{eq:risk_bound}
\end{equation}
so $\mathsf{D}$ can beat both terminal actions only if $\lambda W_{\mathrm{child}}(g)<(1-\rho_g^{\mathrm{res}})\min(R_{\mathsf A},R_{\mathsf R})\leq(1-\rho_g^{\mathrm{res}})c_{\max}n_g/N$: under constant child workload $w_{\mathsf{D}}(t)$, regions too small to justify further computation stop deferring as support area shrinks by a factor of four per level. Since each deferral increments $t$ while $\mathsf{A}$ and $\mathsf{R}$ terminate the branch, the sequential loop finishes in at most $T$ levels. With feasibility defined by $\mathsf{A}\in\mathcal{F}_t(g)$ always, $\mathsf{R}\in\mathcal{F}_t(g)$ iff $\sum_{p\in\omega(g)}b_g(p)>0$, and $\mathsf{D}\in\mathcal{F}_t(g)$ iff $t<T-1$, Eq.~\eqref{eq:decision_rule} selects $a_t^*(g)$ and sets the bounded mask increment to
\begin{equation}
\Delta_t(g)(p)=\mathbf{1}\big[a_t^*(g)=\mathsf{R}\big]\,\big(1-2M_t(p)\big)\,b_g(p),\qquad p\in\omega(g).
\label{eq:delta_inc}
\end{equation}

Once every granule at level $t$ has been adjudicated against $S_t$, disjoint supports allow all increments to sum directly into $M_{t+1}$ via Eq.~\eqref{eq:state_evolution}. Each revised granule then encodes a region-level repair representation conditioned on the completed post-level mask $M_{t+1}$:
\begin{equation}
\begin{aligned}
\mathbf m_g=\mathscr S_{\omega(g)}\Big(&\mathrm{Supp}(\omega(g))\odot\\
\mathrm{Enc}\big([&F_g;\,\sigma(z_g^+);\,\sigma(z_g^-);\\
&\mathscr S(M_{t+1});\,\mathscr S(M_0);\\
&\mathscr W(\Delta_t(g);\omega(g));\,\mathrm{Supp}(\omega(g))]\big)\Big),
\end{aligned}
\label{eq:mem_update}
\end{equation}
where $F_g$ is the fused feature of Eq.~\eqref{eq:evidence_fuse} and $\mathscr{S}_{\omega(g)}$ resamples the output onto $\omega(g)$. Conditioning $\mathbf{m}_g$ on the joint post-level mask $M_{t+1}$ rather than an intermediate mask after $g$'s own edit removes any dependence on intra-level traversal order. Updating $\mathcal{D}_{t+1}=\mathcal{D}_t\cup\{(\omega(g),\mathbf{m}_g)\}_{a_t^*(g)=\mathsf{R}}$, recomputing $\Sigma_{t+1}$ via Supplementary Eq.~\eqref{eq:summary}, and appending level-$t$ actions, geometry, and edit statistics to $\mathcal{E}_{t+1}$ instantiates $\mathcal{U}_{\mathrm{mem}}$ in Eq.~\eqref{eq:state_evolution}. Mask and memory are committed synchronously as a single transition so level $t+1$ observes a consistent state $S_{t+1}$. Supplementary Algorithm~\ref{alg:grcsam} summarizes the complete inference loop.

\subsection{Decoupled Two-Phase Optimization with Surrogate Gradients}
\label{sec:optimization}
Training retains discrete forward decisions while differentiating straight-through action, edit, and shared-mask views (Supplementary Section~\ref{sec:supp_derivations}, Eqs.~\eqref{eq:action_st}--\eqref{eq:mask_st}). Smooth post-flip posteriors supervise executed revisions without the confidence-independent gradients of hard-mask BCE:
\begin{equation}
\begin{gathered}
\begin{aligned}
\hat m_g(p)={}&(1-M_t(p))a_g(p)\\
&{}+M_t(p)\big(1-r_g(p)\big),
\end{aligned}\\
M^{\mathrm{train}}(p)=\begin{cases}
\begin{aligned}
&M_t(p)+a^{\mathrm{ST}}_{g,\mathsf R}\\[-2pt]
&\quad\times\big(\hat m_g(p)-M_t(p)\big),
\end{aligned}&\substack{p\in\omega(g),\\a_t^*(g)=\mathsf R,}\\
M_T^{\mathrm{ST}}(p),&\text{otherwise},
\end{cases}
\end{gathered}
\label{eq:train_mask}
\end{equation}
and optimize
\begin{equation}
\begin{aligned}
\mathcal L_M={}&\mathcal L_M^{\mathrm{BCE}}+\mathcal L_M^{\mathrm{Dice}}\\
={}&-\frac1N\sum_p\Big[M^*\log P\\
&\qquad+(1-M^*)\log(1-P)\Big]\\
&{}+1-\frac{2\sum_pM^{\mathrm{train}}M^*+\varepsilon_p}{\sum_pM^{\mathrm{train}}+\sum_pM^*+\varepsilon_p},
\end{aligned}
\label{eq:mask_loss}
\end{equation}
with $P=\varepsilon_p+(1-2\varepsilon_p)M^{\mathrm{train}}$. Inference returns binary $M_T$; memory learns through downstream losses (Supplementary Eq.~\eqref{eq:mem_grad}).

Child supervision emphasizes the $3$-pixel GT boundary band $\mathcal B_3$ with $w(p)=1+2\mathbf1[p\in\mathcal B_3]$, regularizes parent-logit residuals, and supervises residual risk (Eq.~\eqref{eq:rho_supervision}):
\begin{equation}
\begin{aligned}
\mathcal L_{\mathrm{cb}}&=\frac{\sum_{c,\xi}\sum_{p\in\mathcal P_c^\xi}w(p)
\operatorname{BCE}(L_c^\xi(p),y_c^\xi(p))}
{\sum_{c,\xi}\sum_{p\in\mathcal P_c^\xi}w(p)},\\
\mathcal L_{\mathrm{res}}&=\operatorname{mean}_{c,\xi,p}|\Delta L_c^\xi(p)|^2,\\
\mathcal L_{\mathrm{aux}}&=\alpha_\rho\mathcal L_\rho+
\alpha_b\mathcal L_{\mathrm{cb}}+\alpha_r\mathcal L_{\mathrm{res}},
\end{aligned}
\label{eq:child_aux}
\end{equation}
All auxiliary targets are training-only. Sparse routing stops gradients and localization uses a dedicated memory projection, giving
\begin{equation}
\frac{\partial(\mathcal{L}_E+\mathcal{L}_M)}{\partial\theta_{\mathrm{loc}}}=0,
\label{eq:loc_zero_grad}
\end{equation}
Freezing the calibrated localizer prevents refinement training from shifting its routing distribution. The decoupled objectives are
\begin{equation}
\begin{aligned}
\text{Phase A: }&\min_{\theta_{\mathrm{loc}}}\mathcal L_{\mathrm{loc}},\\
&\text{then calibrate }(\tau_+,\tau_-);\\
\text{Phase B: }&\min_{\theta_{\mathrm{ref}}}\big(\mathcal L_E+\mathcal L_M+\mathcal L_{\mathrm{aux}}\big),\\
&\text{with }\theta_{\mathrm{loc}}\text{ fixed}.
\end{aligned}
\label{eq:phase_obj}
\end{equation}
Phase~B combines inference candidates with training-only teacher-forced child expansion. Supplementary Section~\ref{sec:supp_derivations} details the surrogate gradient paths.

\section{Experimental Setup}
\label{sec:setup}

\paragraph{Benchmarks and Protocol.}
We evaluate native-resolution post-hoc refinement on COCO2017~\cite{lin2014coco}, PASCAL VOC 2012~\cite{everingham2010pascal}, and high-resolution BIG~\cite{cheng2020cascadepsp} (Table~\ref{tab:datasets}), with image-disjoint training, calibration, and test splits. All methods share frozen SAM~2.1 $(I,M_0)$ pairs without test-time GT access. VOC tests COCO zero-shot transfer and in-domain adaptation; BIG tests $2\text{K--}6\text{K}$ images initialized from author-provided DeepLab-SS predicted boxes. Split construction and cross-generator controls are specified in Supplementary Section~\ref{sec:supp_latency}.

\begin{table}[htbp]
	\centering
	\small
	\caption{Dataset splits and initial mask ($M_0$) quality produced by frozen SAM~2.1 Hiera-Large \cite{ravi2025sam2}.}
	\label{tab:datasets}
	\setlength{\tabcolsep}{4pt}
	\begin{adjustbox}{max width=\linewidth}

	\begin{tabular}{lccccc}
		\toprule
		Benchmark & Train & Eval & Mean IoU & Micro IoU & B-IoU \\
		\midrule
		COCO2017 & 1,000 & 512 & 0.8072 & 0.7796 & 0.7138 \\
		VOC 2012 & 1,000 & 512 & 0.7799 & 0.8052 & 0.6226 \\
		BIG & 41 & 100 & 0.7522 & 0.6418 & 0.6293 \\
		\bottomrule
	\end{tabular}

	\end{adjustbox}
\end{table}

\paragraph{Baselines.}
External refiners comprise SegFix~\cite{yuan2020segfix}, CascadePSP~\cite{cheng2020cascadepsp}, SAM~2.1-MultiPass~\cite{ravi2025sam2}, SAMRefiner/++~\cite{lin2025samrefiner}, and $M_0$-box-prompted SAM~\cite{kirillov2023segmentanything}, HQ-SAM2~\cite{ke2023hqsam,ke2024hqsam2}, Light-HQ-SAM~\cite{ke2023hqsam}, and MobileSAM~\cite{zhang2023mobilesam}. GT-box SAM/HQ-SAM2 are separate oracle bounds. Process controls share the evidence network: $B_0$ is $M_0$, $B_2$ disables deferral, and $B_3$ defers at binary entropy $H>0.58$. Component interventions and retrained controls appear in Table~\ref{tab:ablation}.

\paragraph{Evaluation Metrics.}
Quality metrics are instance-mean IoU, pixel-pooled Micro IoU, Boundary IoU (B-IoU; $0.02$-diagonal dilation), and changes from $M_0$. PSR and Deg count improvements/degradations beyond $10^{-6}$; Net ADD/REM measure signed pixel corrections. Process metrics include root deferral, child encodings, parameters, peak VRAM, latency, and FP32 GFLOPs (operator-level FLOP count, $1$ MAC $=2$ FLOPs; preprocessing and CPU operations excluded).

Paired two-sided Wilcoxon tests and $95\%$ paired bootstrap intervals assess differences; $M_0$/area strata and pixelwise ECE/Brier diagnostics probe reliability. Supplementary Sections~\ref{sec:supp_derivations}--\ref{sec:supp_latency} retain definitions and execution details.

\paragraph{Implementation and Training Details.}
The controller has exactly $310{,}331$ parameters ($0.310$M): $35{,}284$ frozen Phase~A and $275{,}047$ trainable Phase~B. Frozen SAM~2.1 has $224{,}446{,}642$ parameters ($224.45$M), giving $224{,}756{,}973$ total ($224.76$M). One image encode serves all levels; deferred children use a native $64\times64$ detail encoder ($3.87$ GFLOPs/child including frozen fine memory attention), batched by $16$. Phase~A is calibrated then frozen before Phase~B training.

Main operating points are $\lambda=2\times10^{-5}$ (COCO), $5\times10^{-5}$ (VOC FT), and $10^{-5}$ (BIG), with unit FN/FP costs. Removal offsets are $-\ln9$ on COCO/BIG and $0$ on VOC FT. Exact module counts, schedules, work-price calibration, hardware, and sweeps are retained in Supplementary Section~\ref{sec:supp_latency}.

\section{Experimental Results and Analysis}
\label{sec:experiments}

We organize the empirical evaluation around four questions: (i) how GrC-SAM2 compares with external prompt-free refiners and oracle bounds across different initial-mask regimes, (ii) how area-scaled three-way deferral compares against two-way and entropy-based control, (iii) which components drive refinement quality and operating-point stability, and (iv) how sequential decisions behave qualitatively across granularity levels.

\subsection{Comparison with External Baselines}
\label{sec:exp_main}

\begin{table*}[!t]
	\centering
	\scriptsize
	\caption{Comparison on COCO2017 ($M_0$: Mean IoU $0.8072$, B-IoU $0.7138$) and VOC 2012 ($M_0$: Mean IoU $0.7799$, B-IoU $0.6226$). Oracle rows receive ground-truth bounding boxes derived from $M^*$ and are separated from prompt-free refiners. Bold marks the best fair no-GT result per column.}
	\label{tab:main_comparison}
	\setlength{\tabcolsep}{2.8pt}
	\begin{adjustbox}{max width=\linewidth}

	\begin{tabular}{lrrrrrrrrrrr}
		\toprule
		Method & Final IoU & $\Delta$IoU & PSR & Deg (\%) & B-IoU & $\Delta$B-IoU & B-PSR & Extra (M) & Total (M) & GFLOPs & VRAM (MB) \\
		\midrule
		\multicolumn{12}{l}{\emph{COCO2017 ($N=512$)}} \\
		\midrule
		SAM (oracle)~\cite{kirillov2023segmentanything} & 0.8078 & -- & -- & -- & 0.7176 & -- & -- & 0.000 & 641.1 & 5,964.7 & 5,740 \\
		HQ-SAM2 (oracle)~\cite{ke2023hqsam,ke2024hqsam2} & 0.8264 & -- & -- & -- & 0.7358 & -- & -- & 0.000 & 224.6 & 1,831.3 & 1,400 \\
		\midrule
		SAM~2.1 (initial $M_0$)~\cite{ravi2025sam2} & 0.8072 & -- & -- & -- & 0.7138 & -- & -- & 0.000 & 224.4 & 1,826.5 & -- \\
		\midrule
		SegFix~\cite{yuan2020segfix}$^{\ddagger}$ & 0.7970 & $-0.0102$ & 0.064 & 33.0 & 0.7017 & $-0.0121$ & 0.074 & 47.406 & 47.4 & 236.0 & 994 \\
		CascadePSP~\cite{cheng2020cascadepsp} & 0.7925 & $-0.0147$ & 0.365 & 63.5 & 0.7033 & $-0.0105$ & 0.398 & 67.683 & 67.7 & 8,887.4 & 4,150 \\
		MobileSAM-init\_box~\cite{zhang2023mobilesam} & 0.7646 & $-0.0426$ & 0.262 & 73.8 & 0.6642 & $-0.0496$ & 0.275 & \textbf{0.000} & \textbf{10.1} & \textbf{81.2} & \textbf{293} \\
		Light-HQ-SAM-init\_box~\cite{ke2023hqsam} & 0.7731 & $-0.0341$ & 0.285 & 71.3 & 0.6723 & $-0.0415$ & 0.318 & \textbf{0.000} & 10.6 & 89.2 & 299 \\
		SAM~2.1-MultiPass~\cite{ravi2025sam2} & 0.8068 & $-0.0004$ & 0.523 & 47.3 & 0.7189 & +0.0051 & 0.535 & \textbf{0.000} & 224.4 & 1,830.2 & 1,453 \\
		SAMRefiner~\cite{lin2025samrefiner} & 0.8039 & $-0.0033$ & 0.455 & 54.3 & 0.7160 & +0.0022 & 0.492 & 641.091 & 641.1 & 5,979.6 & 5,740 \\
		SAMRefiner++~\cite{lin2025samrefiner} & 0.8016 & $-0.0056$ & 0.516 & 48.4 & 0.7142 & +0.0005 & 0.525 & 0.001 & 641.1 & 5,979.6$^{*}$ & 5,748 \\
		SAM-init\_box~\cite{kirillov2023segmentanything} & 0.7967 & $-0.0105$ & 0.443 & 55.7 & 0.7051 & $-0.0086$ & 0.465 & \textbf{0.000} & 641.1 & 5,964.7 & 5,740 \\
		HQ-SAM2-init\_box~\cite{ke2023hqsam,ke2024hqsam2} & 0.8116 & +0.0044 & \textbf{0.553} & 44.5 & 0.7189 & +0.0051 & \textbf{0.555} & \textbf{0.000} & 224.6 & 1,831.3 & 1,400 \\
		GrC-SAM2 (ours) & \textbf{0.8135} & \textbf{+0.0063} & 0.451 & \textbf{24.8} & \textbf{0.7191} & \textbf{+0.0053} & 0.400 & 0.310 & 224.8 & 1,903.0$^{\dagger}$ & 1,718.5 \\
		\midrule
		\multicolumn{12}{l}{\emph{VOC 2012 ($N=512$)}} \\
		\midrule
		SAM (oracle)~\cite{kirillov2023segmentanything} & 0.8253 & -- & -- & -- & 0.6910 & -- & -- & 0.000 & 641.1 & 5,964.7 & 5,740 \\
		HQ-SAM2 (oracle)~\cite{ke2023hqsam,ke2024hqsam2} & 0.8304 & -- & -- & -- & 0.6900 & -- & -- & 0.000 & 224.6 & 1,831.3 & 1,400 \\
		\midrule
		SAM~2.1 (initial $M_0$)~\cite{ravi2025sam2} & 0.7799 & -- & -- & -- & 0.6226 & -- & -- & 0.000 & 224.4 & 1,826.5 & -- \\
		\midrule
		SegFix~\cite{yuan2020segfix}$^{\ddagger}$ & 0.7755 & $-0.0043$ & 0.074 & 28.7 & 0.6173 & $-0.0054$ & 0.096 & 47.406 & 47.4 & 236.0 & 703 \\
		CascadePSP~\cite{cheng2020cascadepsp} & 0.7762 & $-0.0037$ & 0.449 & 54.9 & 0.6101 & $-0.0125$ & 0.480 & 67.683 & 67.7 & 8,887.4 & 4,147 \\
		MobileSAM-init\_box~\cite{zhang2023mobilesam} & 0.7564 & $-0.0235$ & 0.398 & 60.0 & 0.6028 & $-0.0198$ & 0.426 & \textbf{0.000} & \textbf{10.1} & \textbf{81.2} & \textbf{293} \\
		Light-HQ-SAM-init\_box~\cite{ke2023hqsam} & 0.7580 & $-0.0219$ & 0.393 & 60.5 & 0.6008 & $-0.0218$ & 0.420 & \textbf{0.000} & 10.6 & 89.2 & 297 \\
		SAM~2.1-MultiPass~\cite{ravi2025sam2} & 0.7850 & +0.0052 & 0.547 & 44.9 & 0.6409 & +0.0183 & 0.564 & \textbf{0.000} & 224.4 & 1,830.2 & 1,453 \\
		SAMRefiner~\cite{lin2025samrefiner} & 0.8065 & +0.0266 & 0.713 & 28.3 & 0.6736 & +0.0510 & 0.738 & 641.091 & 641.1 & 5,979.6 & 5,739 \\
		SAMRefiner++~\cite{lin2025samrefiner} & \textbf{0.8067} & \textbf{+0.0268} & 0.688 & 30.9 & \textbf{0.6737} & \textbf{+0.0511} & 0.707 & 0.001 & 641.1 & 5,979.6$^{*}$ & 5,749 \\
		SAM-init\_box~\cite{kirillov2023segmentanything} & 0.7977 & +0.0179 & 0.672 & 32.4 & 0.6596 & +0.0370 & 0.699 & \textbf{0.000} & 641.1 & 5,964.7 & 5,740 \\
		HQ-SAM2-init\_box~\cite{ke2023hqsam,ke2024hqsam2} & 0.7973 & +0.0174 & 0.604 & 39.3 & 0.6523 & +0.0297 & 0.602 & \textbf{0.000} & 224.6 & 1,831.3 & 1,400 \\
GrC-SAM2 (zero-shot) & 0.7777 & $-0.0022$ & 0.316 & 61.9 & 0.6019 & $-0.0207$ & 0.246 & 0.310 & 224.8 & 1,903.4$^{\dagger}$ & 1,454.2 \\
GrC-SAM2 (FT, ours) & 0.7993 & +0.0195 & \textbf{0.738} & \textbf{24.8} & 0.6458 & +0.0232 & \textbf{0.742} & 0.310 & 224.8 & 1,898.3$^{\dagger}$ & 1,424.4 \\
		\bottomrule
		\multicolumn{12}{p{0.97\textwidth}}{\scriptsize $^{*}$SAMRefiner forward-compute proxy; LoRA adds $0.001$M parameters ($<0.01$ GFLOPs). $^{\dagger}$Total workload: $1{,}896.7$ GFLOPs base plus $3.87211264$ per child/instance, including frozen memory operations; SAM~2.1's $1{,}826.5$-GFLOP generation pass has a different scope. Separately profiled pure controller: COCO $4.65$ GFLOPs ($\lambda=2\times10^{-5}$), VOC FT $7.61$ ($5\times10^{-5}$), excluding the frozen SAM~2.1 backbone and frozen memory attention. FP32, $1$ MAC $=2$ FLOPs; full $64\times64$ locator-memory grid is a conservative bound. Controller: $310{,}331$ parameters; system: $224{,}756{,}973$ ($0.310$/ $224.8$M rounded). VOC zero-shot uses $\lambda=2\times10^{-5}$. $^{\ddagger}$Official Cityscapes-pretrained HRNet2x-W20. VOC total workload reuses the COCO unit profile.}
	\end{tabular}

	\end{adjustbox}
\end{table*}

Table~\ref{tab:main_comparison} supports scoped editing as a safeguard against global over-editing. On COCO, disjoint active supports preserve confident regions, yielding the strongest no-GT overlap and boundary accuracy while nearly halving degradation relative to HQ-SAM2-init\_box ($24.8\%$ versus $44.5\%$). The lower PSR is consistent with conservative edits: global re-decoding can produce more small wins while also disturbing correct contours. The main operating point costs $1{,}903.0$ GFLOPs ($4.65$ GFLOPs controller).

Zero-shot VOC transfer degrades B-IoU by $2.070\text{pp}$, consistent with a contrast shift in local directional evidence. Three adaptation epochs restore reliable corrections at $1{,}898.3$ GFLOPs ($7.61$ GFLOPs controller), although SAMRefiner++ retains the highest absolute VOC overlap and boundary accuracy. Global re-decoding can recover larger structural omissions beyond the local edit frontier. Pure-controller FP32 compute excludes the frozen SAM~2.1 backbone and frozen memory attention; it is distinct from total workload.

\begin{table}[t]
\centering
\scriptsize
\caption{High-resolution BIG ($N=100$, shared SAM~2.1 $M_0$ from DeepLab-SS boxes; initial Mean IoU $0.7522$, B-IoU $0.6293$). Both GrC-SAM2 rows use $\lambda=10^{-5}$ and removal offset $-2.197$. Bold marks the best result per column.}
\label{tab:big_comparison}
\setlength{\tabcolsep}{3pt}
\begin{adjustbox}{max width=\linewidth}
\begin{tabular}{lrrrrrr}
\toprule
Method & Final IoU & $\Delta$IoU & $\Delta$B-IoU & PSR & Deg (\%) & VRAM (MB) \\
\midrule
SAM~2.1-MultiPass & 0.7498 & $-0.0024$ & +0.0147 & 0.500 & 45.0 & \textbf{1,453} \\
CascadePSP & 0.7655 & +0.0133 & +0.0387 & 0.700 & 26.0 & 5,338 \\
SAMRefiner++ & 0.7670 & +0.0148 & +0.0428 & \textbf{0.740} & \textbf{22.0} & 5,772 \\
SAMRefiner & 0.7685 & +0.0163 & \textbf{+0.0457} & \textbf{0.740} & \textbf{22.0} & 5,764 \\
GrC-SAM2 (zero-shot) & 0.7761 & +0.0239 & +0.0013 & 0.530 & 43.0 & 4,454 \\
GrC-SAM2 (FT, ours) & \textbf{0.7817} & \textbf{+0.0296} & +0.0189 & 0.670 & 29.0 & 4,399 \\
\bottomrule
\end{tabular}
\end{adjustbox}
\end{table}

High-resolution BIG shifts the balance toward native local detail (Table~\ref{tab:big_comparison}). At $2\text{K--}6\text{K}$ resolution, coarse granules span broad image regions; child crops can recover structure lost in downsampled global evidence. Adapted GrC-SAM2 reaches $0.7817$ Mean IoU, while SAMRefiner retains stronger boundary accuracy and lower degradation. Matched Full-minus-$B_2$ tests locate a significant overlap benefit in deferral ($p=2.8\times10^{-3}$ at $\lambda=10^{-5}$), but not a significant boundary benefit. Improved overlap therefore does not imply uniformly finer contours.

\paragraph{Cross-Generator $M_0$ Generalization.}
Cross-generator controls hold the controller fixed while replacing $M_0$ (Table~\ref{tab:cross_generator}). All eight pairings improve overlap and boundaries, supporting transfer of directional residual evidence beyond a particular mask generator. Full exceeds $B_2$ for all COCO generators; on adapted VOC, its near-tie or slight deficit is consistent with the low return from further splitting analyzed below.

\begin{table*}[!t]
\centering
\scriptsize
\caption{Cross-generator $M_0$ generalization ($512$ instances per row). COCO uses removal offset $-2.197$, $\lambda=10^{-5}$; VOC uses offset $0.0$, $\lambda=5\times10^{-5}$ and the adapted controller. Deltas are relative to the row's $M_0$.}
\label{tab:cross_generator}
\setlength{\tabcolsep}{3pt}
\begin{adjustbox}{max width=\linewidth}
\begin{tabular}{llrrrrrrr}
\toprule
Dataset & $M_0$ generator & $M_0$ IoU & $B_2$ IoU & GrC-SAM2 IoU & $\Delta$IoU (pp) & $\Delta$B-IoU (pp) & Deg (\%) & Child Enc. \\
\midrule
COCO & SAM2.1 & 0.8072 & 0.8133 & 0.8138 & +0.659 & +0.503 & 25.2 & 2,804 \\
COCO & SAM-init\_box & 0.7967 & 0.8043 & 0.8046 & +0.792 & +0.722 & 22.3 & 1,196 \\
COCO & MobileSAM-init\_box & 0.7646 & 0.7705 & 0.7710 & +0.637 & +0.544 & 21.7 & 2,344 \\
COCO & Light-HQ-SAM-init\_box & 0.7731 & 0.7770 & 0.7772 & +0.409 & +0.292 & 26.2 & 1,636 \\
VOC & SAM2.1 & 0.7799 & 0.7993 & 0.7993 & +1.946 & +2.322 & 24.8 & 212 \\
VOC & SAM-init\_box & 0.7977 & 0.8052 & 0.8052 & +0.748 & +0.955 & 37.1 & 168 \\
VOC & MobileSAM-init\_box & 0.7564 & 0.7642 & 0.7642 & +0.778 & +1.128 & 35.0 & 184 \\
VOC & Light-HQ-SAM-init\_box & 0.7580 & 0.7650 & 0.7650 & +0.702 & +1.272 & 32.4 & 84 \\
\bottomrule
\end{tabular}
\end{adjustbox}
\end{table*}

\begin{figure}[!t]
\centering
\includegraphics[width=\columnwidth,height=0.20\textheight,keepaspectratio]{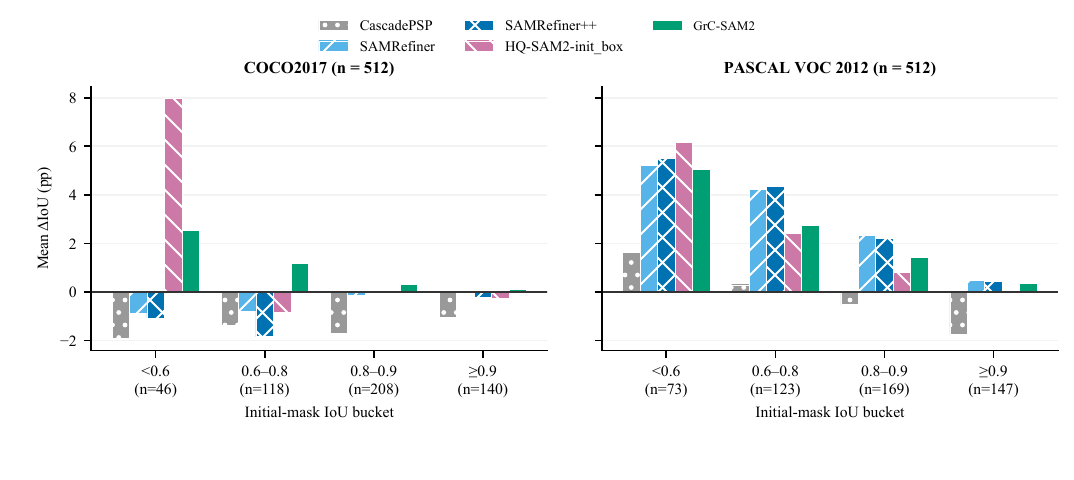}
	\caption{Mean $\Delta$IoU (percentage points) stratified by initial mask quality $M_0$ on COCO2017 and PASCAL VOC 2012.}
	\label{fig:m0_buckets}
\end{figure}

The $M_0$ strata in Fig.~\ref{fig:m0_buckets} isolate the edit-scope mechanism. GrC-SAM2 remains positive across every quality stratum, whereas global refiners can recover gross failures yet erode accurate masks: HQ-SAM2-init\_box gains $7.97\text{pp}$ in the lowest COCO stratum but loses $0.24\text{pp}$ in the highest. Accepting clean supports decouples error recovery from gratuitous changes to the existing silhouette.

\subsection{Three-Way Process Control and Cost--Quality Trade-off}
\label{sec:exp_process}

Phase~A concentrates inspection before recursive control (Table~\ref{tab:phase_a_loc}). On COCO, selecting roughly $2$--$3\%$ of roots captures over half the directional error mass; empty frontiers terminate immediately. VOC activates more roots, consistent with its larger repair workload. This evaluation separates sparse candidate coverage from Phase~B's decision to edit or split.

\begin{table}[t]
	\centering
	\footnotesize
	\caption{Phase~A sparse directional error localization audit ($N=512$ per benchmark). Root Ratio is the fraction of $32\times 32$ root granules selected; AUC measures pooled micro error-mass coverage.}
	\label{tab:phase_a_loc}
	\setlength{\tabcolsep}{3pt}
	\begin{adjustbox}{max width=\linewidth}

	\begin{tabular}{llrrrrrr}
		\toprule
		Dataset & Dir. & AUC & Prec. & Rec. & $F_2$ & Root (\%) & $K{=}0$ (\%) \\
		\midrule
		COCO2017 & ADD & 0.728 & 0.174 & 0.562 & 0.389 & 3.02 & 7.81 \\
		COCO2017 & REM & 0.908 & 0.085 & 0.652 & 0.278 & 1.95 & 7.81 \\
		VOC 2012 & ADD & 0.800 & 0.132 & 0.570 & 0.342 & 5.99 & 0.98 \\
		VOC 2012 & REM & 0.904 & 0.100 & 0.515 & 0.282 & 3.85 & 0.98 \\
		\bottomrule
	\end{tabular}

	\end{adjustbox}
\end{table}

Table~\ref{tab:process_quality} tests whether recursion buys useful evidence. Lowering $\lambda$ increases inspection but need not improve boundaries. Entropy-based $B_3$ repeatedly expands uncertain supports because uncertainty alone does not price expected residual error after refinement.

\begin{table*}[!t]
\centering
\scriptsize
\caption{Process-control quality and resource overhead under matched fixed checkpoints ($N=512$). VOC $B_3$ uses $H>0.58$. Native $64^2$ children use batches of $16$. Deltas are relative to $M_0$; latency in ms, VRAM in MB.}
\label{tab:process_quality}
\label{tab:process_compute}
\setlength{\tabcolsep}{2pt}
\begin{adjustbox}{max width=\textwidth}
\begin{tabular}{lrrrrrrrrrrr}
\toprule
Variant & Final IoU & $\Delta$Micro & $\Delta$B-IoU & PSR & Deg & Defer & Child Enc. & Enc/D & GFLOPs & Latency & VRAM \\
 & & (pp) & (pp) & (\%) & (\%) & (\%) & & & & (ms) & (MB) \\
\midrule
\multicolumn{12}{l}{\emph{COCO2017 ($N=512$, removal offset $-2.197$)}} \\
\midrule
$B_0$ (initial $M_0$) & 0.80719 & 0.000 & 0.000 & 0.0 & 0.0  & 0.00 & 0 & n/a & not profiled & n/a & n/a  \\
$B_2$ (two-way) & 0.81334 & +2.221 & +0.537 & 45.1 & 24.8  & 0.00 & 0 & n/a & 1,896.7 & 276.9 & 1,418  \\
GrC-SAM2 ($\lambda=2\times10^{-5}$) & 0.81350 & +2.383 & +0.531 & 45.1 & 24.8  & 1.20 & 836 & 4.00 & 1,903.0 & 494.4 & 1,718.5  \\
GrC-SAM2 ($\lambda=10^{-5}$) & 0.81378 & +2.558 & +0.503 & 44.7 & 25.2  & 3.92 & 2,804 & 4.09 & 1,917.9 & 335.5 & 1,943  \\
$B_3$ ($H>0.58$) & 0.81205 & +2.516 & $-0.010$ & 38.7 & 31.3  & 10.52 & 110,086 & 59.96 & 2,729.2 & 2,122.5 & 7,906  \\
\midrule
\multicolumn{12}{l}{\emph{VOC 2012 ($N=512$, removal offset $0.0$)}} \\
\midrule
$B_2$ (two-way) & 0.79931 & +2.593 & +2.329 & 73.8 & 24.8  & 0.00 & 0 & n/a & 1,896.7 & 411.7 & 1,416  \\
GrC-SAM2 (FT, $\lambda=5\times10^{-5}$) & 0.79932 & +2.599 & +2.322 & 73.8 & 24.8  & 0.16 & 212 & 4.00 & 1,898.3 & 690.3 & 1,424.4  \\
$B_3$ ($H>0.58$) & 0.78127 & +0.424 & +0.003 & 55.7 & 43.2  & 22.54 & 403,706 & 52.61 & 4,949.8 & 12,006.6 & 7,427.2  \\
\bottomrule
\multicolumn{12}{p{0.97\textwidth}}{\scriptsize GFLOPs: $1{,}896.7$ no-child base plus $3.87211264$ per child/instance, including frozen memory operations. Pure-controller means at the main COCO/VOC FT points are $4.65$/$7.61$ GFLOPs (FP32; $1$ MAC $=2$ FLOPs), excluding the frozen SAM~2.1 backbone and frozen memory attention; locator-memory context uses the full $64\times64$ grid as a conservative bound. COCO $2\times10^{-5}$ and VOC Full/$B_3$ use unified timing; remaining rows are recorded separately.}

\end{tabular}
\end{adjustbox}
\end{table*}

Residual-risk pricing bounds this recursion (Table~\ref{tab:process_quality}). COCO GrC-SAM2 at $\lambda=10^{-5}$ uses $39.3\times$ fewer children than $B_3$ while improving overlap and boundaries; VOC shows the same qualitative separation. Deferred roots have lower predicted residual-risk ratios than non-deferred roots (COCO: $0.696$ versus $0.893$; VOC FT: $0.494$ versus $0.828$ at the main operating points). This is consistent with selecting supports where child evidence is expected to reduce remaining risk, rather than treating all high-entropy contours as equally profitable.

\begin{figure}[!t]
\centering
\includegraphics[width=\columnwidth,height=0.25\textheight,keepaspectratio]{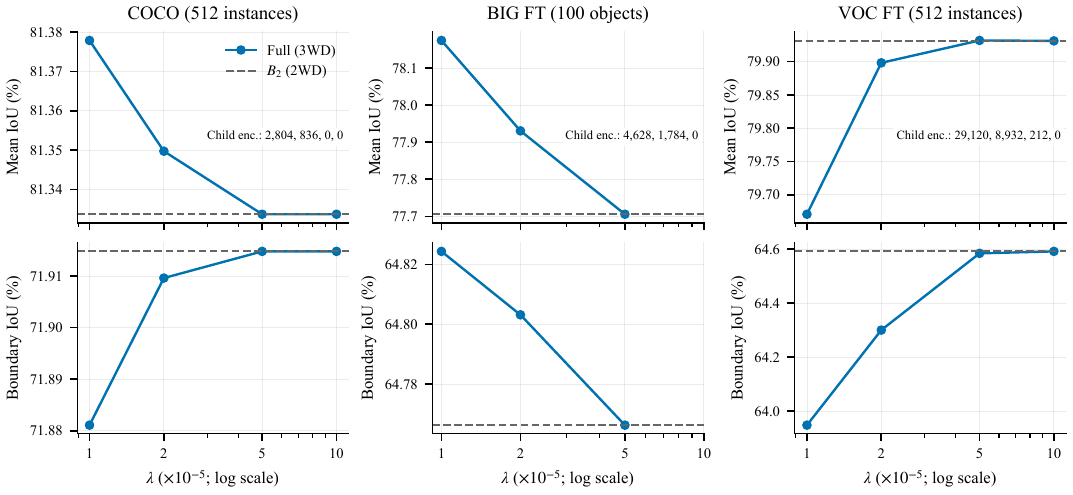}
\caption{Full three-way control versus $B_2$ across $\lambda$ on COCO, BIG FT, and VOC FT. Dataset panels use independent vertical scales; the displayed child counts follow increasing $\lambda$. BIG gains in Mean IoU contrast with the standard-resolution boundary trade-off.}
\label{fig:pareto}
\label{fig:process_figs}
\end{figure}

The Full--$B_2$ comparison reveals a resolution-dependent return (Fig.~\ref{fig:pareto}). On BIG FT, splitting yields a significant $+0.468\text{pp}$ overlap gain at $\lambda=10^{-5}$. On roughly $500$-pixel COCO/VOC images, roots already resolve much of the useful structure: COCO overlap differences are nonsignificant and boundary shifts are small but negative. Properly priced VOC deferral nearly matches $B_2$; forcing the lower price instead triggers $29{,}120$ child encodings and harms both metrics. Early stopping is therefore a useful controller outcome, while native child inspection remains beneficial when coarse supports hide recoverable detail.

Supplementary Table~\ref{tab:supp_child_efficiency} separates measured native-child execution from arithmetic crop-re-encoding estimates.

\subsection{Ablation Study and Decision-Shift Analysis}
\label{sec:exp_ablation}

Table~\ref{tab:ablation} compares inference-only interventions and separately retrained controls on COCO2017 at the fixed $\lambda=10^{-5}$ operating point.

\begin{table*}[!t]
\centering
\scriptsize
\caption{COCO2017 ablations ($N=512$, $\lambda=10^{-5}$). Eval Mode distinguishes inference-time intervention on the fixed Full checkpoint from separately retrained A3/A5 models. Full is the unchanged reference. All boundary and Micro deltas are relative to $M_0$; Child ratio is relative to Full.}
\label{tab:ablation}
\setlength{\tabcolsep}{3pt}
\begin{adjustbox}{max width=\linewidth}
\begin{tabular}{llrrrrrrr}
\toprule
Variant & Eval Mode & Final IoU & $\Delta$Micro (pp) & $\Delta$B-IoU (pp) & Deg (\%) & Defer (\%) & Child Enc. & Child ratio \\
\midrule
Full ($\lambda=10^{-5}$) & inference-time & 0.81378 & +2.558 & +0.503 & 25.2 & 3.92 & 2,804 & 1.00$\times$ \\
A1: no removal shift & inference-time & 0.81382 & +2.451 & +0.423 & 33.4 & 4.93 & 3,508 & 1.25$\times$ \\
A2: no deferral ($B_2$) & inference-time & 0.81334 & +2.221 & +0.537 & 24.8 & 0.00 & 0 & 0.00$\times$ \\
A3: no dynamic memory & inference-time & 0.81373 & +2.533 & +0.509 & 25.0 & 3.92 & 2,740 & 0.98$\times$ \\
A4: no fine context $C_g$ & inference-time & 0.80797 & +1.025 & $-0.016$ & 19.3 & 41.41 & 28,984 & 10.34$\times$ \\
A5: no Haar frequency & inference-time & 0.81287 & +2.736 & +0.002 & 30.7 & 9.03 & 6,632 & 2.37$\times$ \\
A6: no FiLM instance guide & inference-time & 0.80791 & +1.602 & $-0.169$ & 41.2 & 2.12 & 1,488 & 0.53$\times$ \\
A7: no native child detail & inference-time & 0.81368 & +2.474 & +0.524 & 24.8 & 3.92 & 3,032 & 1.08$\times$ \\
A8: no parent anchor & inference-time & 0.81373 & +2.463 & +0.504 & 25.2 & 3.92 & 2,748 & 0.98$\times$ \\
A9: no residual-risk cost & inference-time & 0.81019 & +2.425 & $-0.443$ & 35.9 & 60.22 & 104,952 & 37.43$\times$ \\
A3: no dynamic memory & retrained & 0.81375 & +2.554 & +0.451 & 26.0 & 5.54 & 7,000 & 2.50$\times$ \\
A5: no Haar frequency & retrained & 0.81382 & +2.607 & +0.409 & 26.8 & 7.06 & 11,680 & 4.17$\times$ \\
\bottomrule
\end{tabular}
\end{adjustbox}
\end{table*}

Table~\ref{tab:ablation} distinguishes fixed-checkpoint interventions from retraining. Removing residual-risk pricing ($A_9$) multiplies child workload by $37.4\times$ and makes boundary gain negative. This intervention supports the role of Eq.~\eqref{eq:risk_D} in preventing ambiguous evidence from driving runaway splitting.

Fine context ($A_4$) and FiLM instance conditioning ($A_6$) provide the largest quality contribution: disabling either removes nearly all overlap gain. Without context, unresolved ambiguity also drives excessive splitting. Removing the deletion offset ($A_1$) barely changes Mean IoU but increases degradation and worsens boundaries, showing why mean overlap alone misses harmful removal. The offset changes the decision operating point rather than improving symmetric probability calibration.

Retrained $A_3/A_5$ clarify the roles of repair memory and Haar cues. Both recover essentially Full Mean IoU, yet lose boundary accuracy and require $2.50\times$/$4.17\times$ as many child encodings. Their benefit is sharper evidence and earlier resolution of ambiguity, rather than an indispensable raw-overlap gain. Inference-only removal additionally measures dependence on features present during training and should not be interpreted as achievable performance without a branch. Native child detail ($A_7$) and parent anchoring ($A_8$) have small effects on standard-resolution COCO; matched high-resolution BIG ablations remain an open check.

Supplementary Section~\ref{sec:supp_lever_c} and Table~\ref{tab:supp_lever_c} compare coupled cost reweighting with a decoupled removal offset on $128$ matched instances. The offset reduces harmful removal at nearly unchanged IoU gain, while stronger FN/FP reweighting raises degradation and child workload. REMOVE ECE and Brier worsen on identical supports, identifying an operating-point shift rather than improved probability calibration.

\subsection{Qualitative Refinement and Sequential Decision Dynamics}
\label{sec:exp_qual}

\begin{figure*}[!t]
	\centering
	\begin{minipage}[t]{0.455\textwidth}
		\centering
		\includegraphics[width=\linewidth]{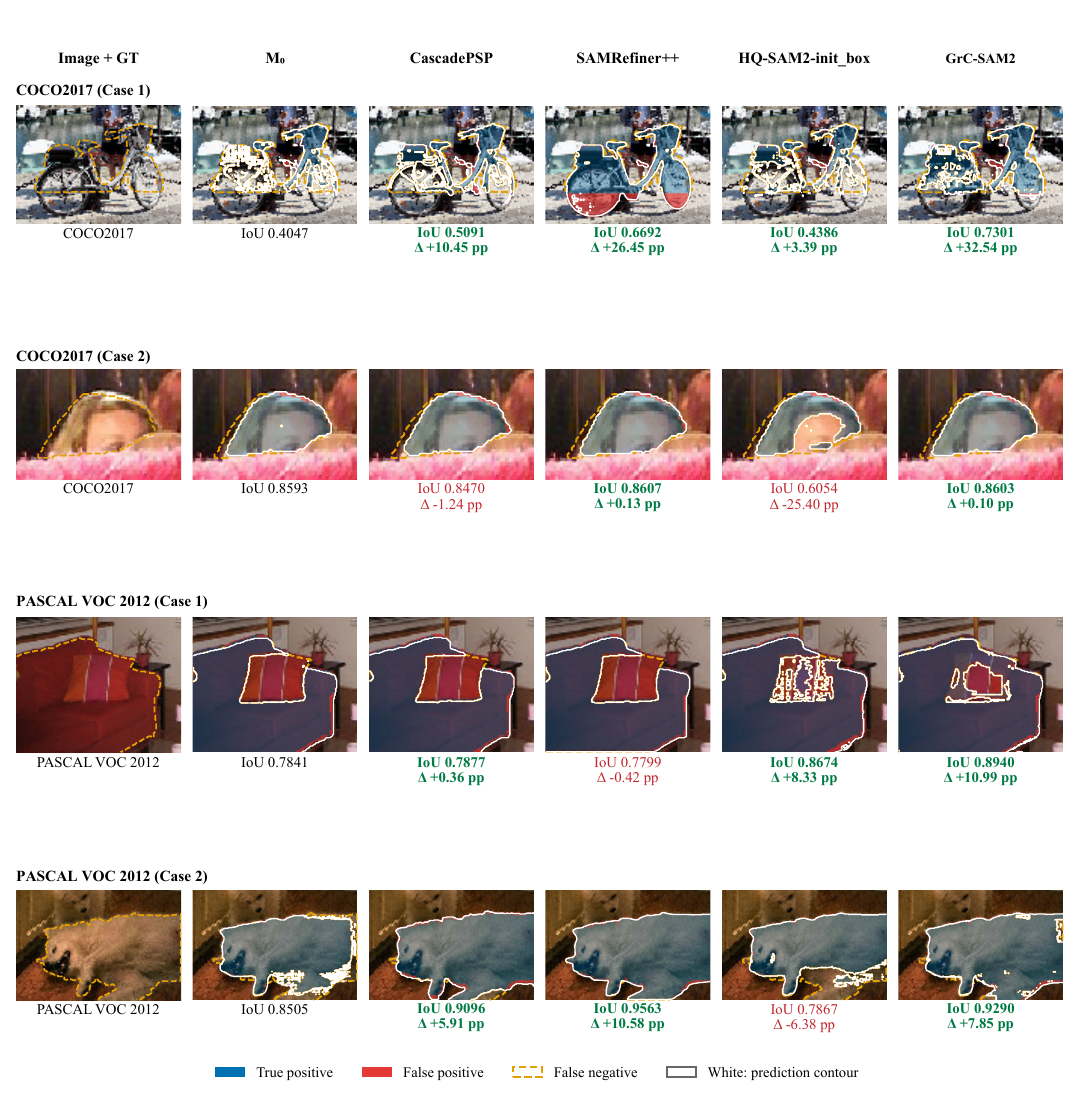}
		\caption{Qualitative comparison against external prompt-free refiners on COCO2017 (rows~1--2) and PASCAL VOC 2012 (GrC-SAM2~(FT), rows~3--4). Panels show clean translucent blue TP, vivid red FP, and pale dashed amber FN; white contours outline each prediction. Red values mark degradation relative to $M_0$.}
		\label{fig:ext_qual}
	\end{minipage}\hfill
	\begin{minipage}[t]{0.455\textwidth}
		\centering
		\includegraphics[width=\linewidth]{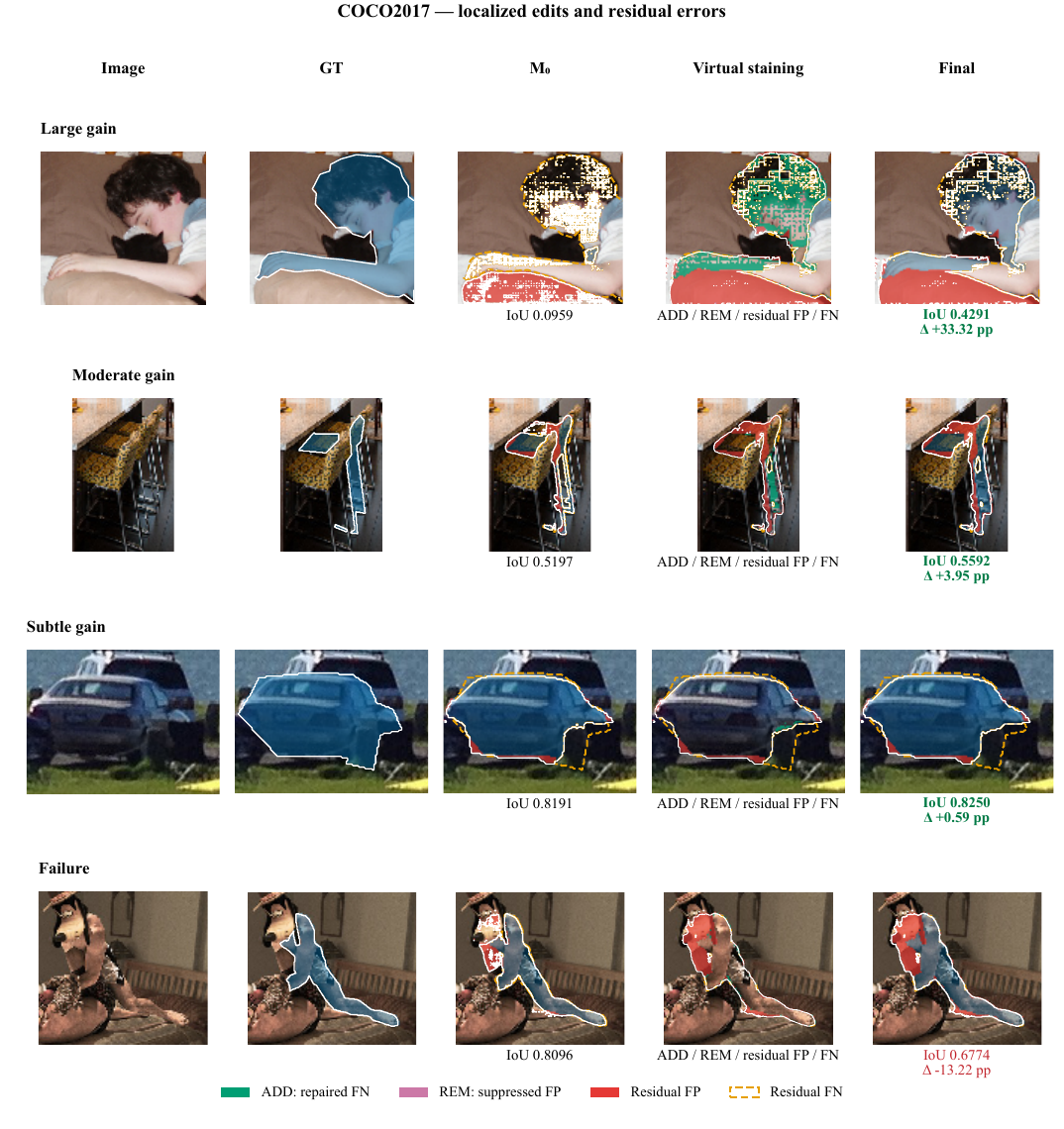}
		\caption{Four-stratum virtual-staining visualizations on COCO2017 showing repaired omissions (ADD), suppressed false alarms (REM), and residual errors across large, moderate, subtle, and failure cases relative to $M_0$. Corresponding PASCAL VOC 2012 (GrC-SAM2~(FT)) visualizations appear in Supplementary Fig.~\ref{fig:supp_voc_qual}.}
		\label{fig:virtual_staining}
	\end{minipage}
\end{figure*}

Fig.~\ref{fig:ext_qual} shows complementary consequences of edit scope. The bicycle row recovers thin structure, while the high-$M_0$ row preserves a silhouette that global re-decoding damages. On VOC, the sofa cushion illustrates recovery of a large omission ($0.7841\to0.8940$ IoU), but its enclosed residual pocket lies outside the static frontier $\mathcal G_0$. Supplementary Section~\ref{sec:supp_wake} tests neighbor-triggered expansion for this failure mode.

\begin{figure}[!t]
	\centering
	\includegraphics[width=0.92\columnwidth]{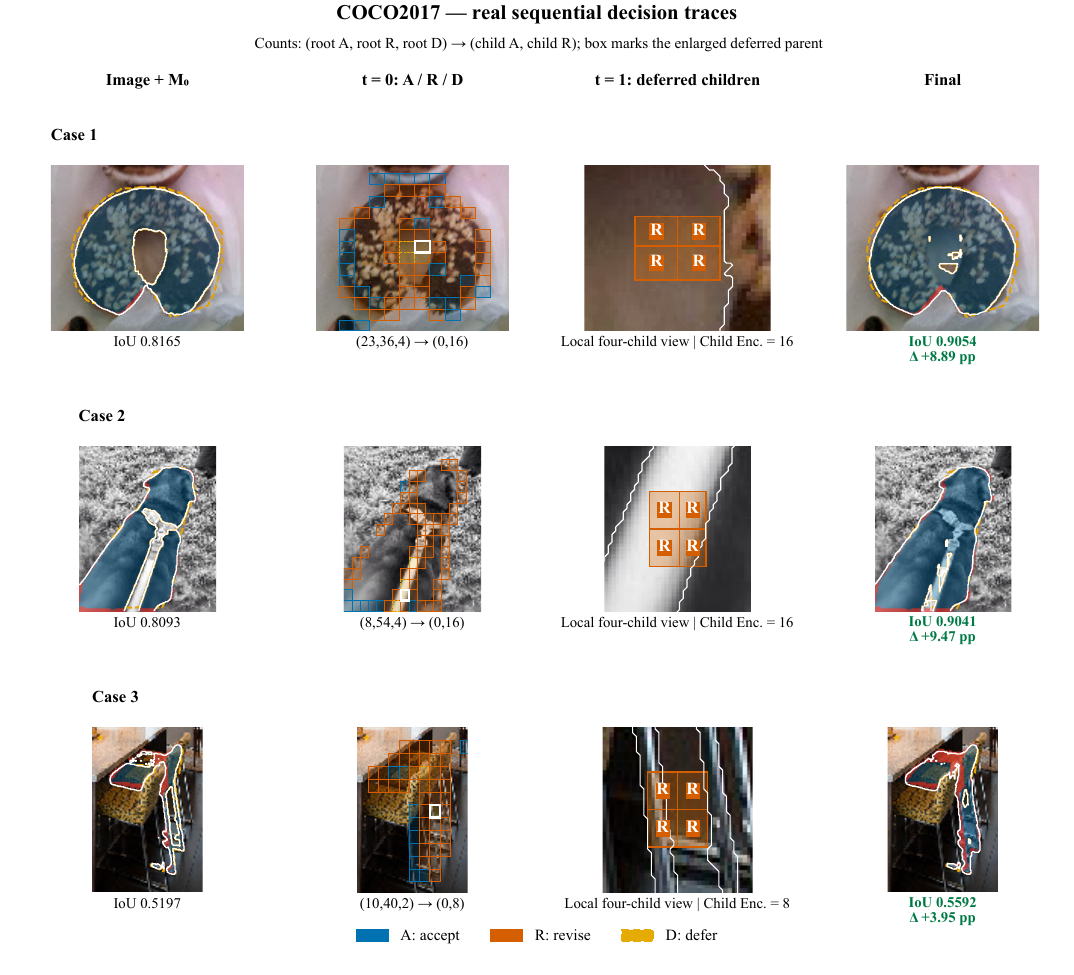}
	\caption{Real sequential three-way decision traces on COCO2017 from level $t=0$ to level $t=1$. Stable interior and clean background granules terminate early via Accept ($\mathsf{A}$) or immediate Revise ($\mathsf{R}$); only ambiguous boundary regions are deferred ($\mathsf{D}$) and partitioned into finer child granules at $t=1$. Corresponding PASCAL VOC 2012 (GrC-SAM2~(FT)) traces appear in Supplementary Fig.~\ref{fig:supp_voc_qual}.}
	\label{fig:seq_3wd}
\end{figure}

Fig.~\ref{fig:virtual_staining} separates the mechanism of correction from the final mask. Signed ADD/REM staining exposes repaired omissions, suppressed false alarms, and residual errors across large, moderate, subtle, and failure cases. Successful edits follow localized error bands; failure rows reveal erroneous flips under appearance ambiguity. These examples show both the protection afforded by restricted supports and the cost of incorrect local evidence.

Fig.~\ref{fig:seq_3wd} makes deferral operational: real $t=0\to1$ traces show terminal roots leaving the frontier while only marked ambiguous supports produce four finer children. Accept preserves a support; Revise commits an immediate directional edit; Defer obtains new evidence before a terminal decision. The COCO donut improves from $0.8807$ ($B_2$) to $0.9054$, illustrating a profitable local split.

Supplementary diagnostics retain paired bootstrap intervals, adaptation curves, calibration, object-size strata, all-instance gain distributions, and latency. The size analysis also identifies small-object support dilution, where coarse cells mix sparse foreground with dominant surrounding background.

\section{Discussion and Limitations}
\label{sec:discussion}

Globally conditioned directional evidence determines where and how to edit; disjoint supports and risk-priced deferral bound edit scope and recursion. This separation supports localized correction while limiting global over-editing and uncontrolled splitting (Section~\ref{sec:experiments}).

Three practical limitations remain in the current instantiation. First, GrC-SAM2 builds its coarse hierarchy on a regular grid and fixes the initial frontier $\mathcal{G}_0$ prior to sequential adjudication. While this guarantees exact disjointness of $\omega(g)$ (Section~\ref{sec:granular_state}), grid cells do not conform to object contours and leave pixels outside $\mathcal{G}_0$ unedited. When a large omission spans several adjacent coarse cells (Fig.~\ref{fig:ext_qual}), boundary cells enter $\mathcal{G}_0$ while uniform interior cells remain unactivated; the neighbor-triggered expansion prototype in Supplementary Section~\ref{sec:supp_wake} indicates that simple local propagation can recover such enclosed regions without retraining.

Second, because GrC-SAM2 performs localized mask revision rather than full-object re-decoding, its gains are bounded when an initial mask misses major semantic parts or suffers from severe global corruption. On very small targets, fixed-stride coarse supports also mix sparse foreground pixels with dominant surrounding background, leaving less margin for reliable local edits (Supplementary Fig.~\ref{fig:supp_size}). Because the directional evidence heads rely on local appearance contrast around the initial contour, cross-domain shifts in image statistics can also reduce zero-shot recall and require brief in-domain fine-tuning to recalibrate the decision boundary.

Third, asymmetric error pricing or removal logit offsets optimize the Bayes-risk operating point rather than symmetric probability calibration; as seen in the reliability diagnostics (Supplementary Fig.~\ref{fig:supp_ece}), stronger false-alarm suppression can increase raw pixelwise calibration error even as task-level mask quality improves. Under standard-resolution single-image refinement, the incremental quality gain of dynamic repair memory remains smaller than that of global instance conditioning and directional evidence, whereas longer multi-step or multi-frame video refinement horizons would place greater weight on accumulated repair memory.

\section{Conclusion and Future Work}
\label{sec:conclusion}

GrC-SAM2 formulates prompt-free mask refinement as sequential Accept, bidirectional Revise, and Defer decisions over disjoint supports. Instance-conditioned spatial--frequency evidence and repair memory guide risk-priced refinement with shared pre-level reads and synchronous updates. The compact controller improves COCO2017 refinement, adapts to VOC, and attains the highest evaluated BIG Mean IoU. Its limits include zero-shot domain shift, stronger BIG boundary accuracy from global re-decoders, and resolution-dependent gains over two-way control.

Future work will replace regular grids with contour-aligned or topology-aware granules coupled with dynamic neighbor-triggered frontier expansion to address enclosed interior omissions and small-object support dilution. Jointly learning risk--cost parameters alongside the evidence heads could further remove manual operating-point tuning under domain shift. Extending sequential three-way process control to video object segmentation is another promising direction, where multi-frame propagation directly amplifies the role of accumulated repair memory.

Code and an interactive demonstration are publicly available at \url{https://github.com/GrC-Philip-yu/GrC-SAM}.

\bibliographystyle{IEEEtran}

\bibliography{reference_options,Grc-SAM_Reference}

\FloatBarrier
\label{MainTextLastPage}
\clearpage
\pagestyle{plain}
\hypersetup{pageanchor=false}
\setcounter{page}{1}
\renewcommand{\thepage}{A\arabic{page}}

\appendices
\setcounter{section}{0}
\setcounter{table}{0}
\setcounter{figure}{0}
\renewcommand{\thesection}{S\arabic{section}}
\renewcommand{\thesectiondis}{S\arabic{section}}
\renewcommand{\thetable}{S\arabic{table}}
\renewcommand{\thefigure}{S\arabic{figure}}
\renewcommand{\theHsection}{supp.\arabic{section}}
\renewcommand{\theHtable}{supp.\arabic{table}}
\renewcommand{\theHfigure}{supp.\arabic{figure}}

\twocolumn[\noindent\rule{\textwidth}{1pt}\par\vspace{4pt}
{\large\bfseries Supplementary Material}\par\vspace{2pt}
{\small\emph{GrC-SAM2: Granularity-Driven Sequential Three-Way Decisions for SAM Mask Refinement}}\par\vspace{4pt}
\noindent\rule{\textwidth}{0.5pt}\par\vspace{8pt}]

\section{Algorithm and Mathematical Derivations}
\label{sec:supp_derivations}

\subsection{Memory construction and read}
To integrate prior corrections, the refinement memory $\mathcal{H}_t=(\mathcal{D}_t,\Sigma_t,\mathcal{E}_t)$ stores region-level repair representations $\mathcal{D}_t=\{(\omega_j,\mathbf{m}_j)\}$, a global summary $\Sigma_t$, and a decision history $\mathcal{E}_t$. Let $\Gamma_g$ be the query grid over an observation window $W_g\supseteq\tilde{\omega}(g)$ and let $\mathscr{W}$ denote the zero-padded, support-masked warp of a region-supported map onto $\Gamma_g$. With $\alpha_{b,p}$ denoting the overlap area between summary cell $b$ and pixel $p$, the global summary aggregates repairs by area weighting,
\begin{equation}
\Sigma_t(b) = \frac{\sum_{j}\sum_{p\in\omega_j}\alpha_{b,p}\,\mathbf{m}_j(p)}{\sum_{j}\sum_{p\in\omega_j}\alpha_{b,p}+\varepsilon_{\Sigma}},
\label{eq:summary}
\end{equation}
preventing any cell from being dominated by granule count. Granule $g$ reads four memory components summed on a single token grid via Eq.~\eqref{eq:mem_read}, where $B_0^{\mathrm{ref}}=\Pi_{\mathrm{ref}}(B_{\mathrm{raw}})$ is the refinement-projected base memory, $\sigma(\alpha_\Sigma)$ gates the global summary, and $\mathbf{h}_{g,t}$ encodes the latest historical decision intersecting $W_g$ (its action, current and parent granule geometry, and edit statistics). Queries are constructed as $Q_g=\mathscr{S}(F_G^{(g)};\Gamma_g)$, reusing the single-pass full-image maps $(F_G,F_L)$ across all depths. Because $\mathbf{m}_j$ and $\operatorname{Meta}$ are learnable, supervision at level $t+1$ propagates through $K_g$ back to repairs committed at level $t$. In parallel, the current mask enters local observation through a differentiable view $M_t^{\mathrm{view}}$ whose forward value equals the binary mask $M_t$ while preserving gradient connectivity to prior sparse edits (Section~\ref{sec:optimization}).

\subsection{Haar and native-child details}
The observation stack $\mathbf{X}_g^{\mathrm{obs}}$ is defined in Eq.~\eqref{eq:obs_stack}, where $\mathbf{X}_g^{\mathrm{vis}}$ carries appearance and mask channels and $\mathrm{Coord}_g$ encodes global and relative spatial coordinates. The 2D Haar transform in Eq.~\eqref{eq:haar} is orthogonal, $\|\mathrm{Haar}(\mathbf{X}_g^{\mathrm{vis}})\|_2=\|\mathbf{X}_g^{\mathrm{vis}}\|_2$, preserving signal energy prior to learned encoding; for any constant block $a=b=c=d=v$, one obtains $\mathrm{LH}=\mathrm{HL}=\mathrm{HH}=0$ and $\mathrm{LL}=2v$, so detail bands vanish on uniform interiors and isolate structural transitions where residual errors concentrate. At depth $t\geq1$, the native $64\times64$ child detail encoder in Eq.~\eqref{eq:native_child} injects local appearance and mask cues without re-encoding the full image through the backbone.

\subsection{Localization projections and context}
Each root is conditioned on the fixed foreground-pooled instance reference $\mathbf{g}_0$ of Eq.~\eqref{eq:global_ref}, where $\bar{M}_0$ is $M_0$ area-pooled to the spatial grid of $F_G$, remaining fixed across all refinement levels.

Let $\mathbf{X}_i^{\mathrm{root}}$ denote descriptors sampled uniformly inside $\omega(g_i)$, combining local features $F_L$, image color, mask values, and global and relative coordinates. Averaging them yields $\mathbf{d}_i$, which retains channel means but discards how features and coordinates co-vary across $\omega(g_i)$: a sharp contour and scattered texture with identical means produce the same $\mathbf{d}_i$ despite distinct error densities. A layout-preserving encoder therefore operates directly on $\mathbf{X}_i^{\mathrm{root}}$ prior to pooling,
\begin{equation}
\begin{aligned}
H_{\mathrm{loc},i} &= f_{\mathrm{loc}}\big([\mathbf{d}_i;\, P_0\mathbf{g}_0]\big), \\
H_{\mathrm{patch},i} &= W_p\Big[\operatorname{AvgPool}\big(\phi_{\mathrm{patch}}(\mathbf{X}_i^{\mathrm{root}})\big);\\
&\qquad\operatorname{MaxPool}\big(\phi_{\mathrm{patch}}(\mathbf{X}_i^{\mathrm{root}})\big)\Big],
\end{aligned}
\label{eq:loc_features}
\end{equation}
where $P_0$ projects the instance reference into the descriptor space.

Small root supports also lack surrounding structure. To capture broader context without dense full-image attention, neighboring roots share a regional context unit $u$ spanning the union of their contextual neighborhoods $\tilde{\omega}$. A single memory-attention layer \cite{ravi2025sam2} followed by a dedicated context projection $\mathcal{P}_{\mathrm{loc}}$ lets regional queries from $F_G$ attend to the initial memory,
\begin{equation}
\begin{aligned}
C_u &= \mathcal{P}_{\mathrm{loc}}\!\big(\operatorname{MemAttn}^{(1)}(Q_u,\, B_0^{\mathrm{loc}})\big), \\
B_0^{\mathrm{loc}} &= \Pi_{\mathrm{loc}}(B_{\mathrm{raw}}),
\end{aligned}
\label{eq:coarse_ctx}
\end{equation}
and $C_u$ is resampled onto each member root's support $\omega(g_i)$ and averaged into $\mathbf{c}_i$, forming the regional context map $C_{\mathrm{root}}$. The projection $\Pi_{\mathrm{loc}}$ is dedicated to localization while refinement reads $B_{\mathrm{raw}}$ through a separate projection, preventing subsequent refinement updates from shifting the calibrated score distribution of Eq.~\eqref{eq:thr_cal}.

Regional context modulates the combined local representation via
\begin{equation}
\begin{aligned}
\widetilde H ={}& \big(1+\tanh\gamma_{\mathrm{loc}}(C_{\mathrm{root}})\big)\\
&{}\odot\big(H_{\mathrm{loc}}+\psi(H_{\mathrm{patch}})\big)
+\beta_{\mathrm{loc}}(C_{\mathrm{root}}).
\end{aligned}
\label{eq:loc_film}
\end{equation}
Because $1+\tanh\gamma_{\mathrm{loc}} \in (0,2)$, regional context can attenuate or amplify local cues by at most a factor of two without inverting their sign. Separate addition and removal heads additionally receive $\mathbf{c}_i$ through a residual path,
\begin{equation}
\ell_i^{\xi} = \mathrm{Head}_{\xi}^{\mathrm{loc}}(\widetilde{H})_i + \big[W_f\mathbf{c}_i + \mathbf{b}_f\big]_{\xi}, \qquad \xi \in \{+,-\},
\label{eq:loc_logits}
\end{equation}
ensuring that region-level cues inform the prediction even when local appearance is uninformative. Eqs.~\eqref{eq:loc_loss} and~\eqref{eq:loc_logits} determine the initial frontier $\mathcal{G}_0$, which Section~\ref{sec:evidence} resolves at pixel level.

\subsection{Straight-through action and mask gradients}
At inference, routing thresholds, risk minimization, binary flips, and hierarchical expansion are discrete. Straight-through surrogates retain these forward semantics while passing gradients through evidence, memory, and terminal quality. Smooth post-flip supervision in Eq.~\eqref{eq:train_mask} avoids the confidence-independent hard-mask BCE derivative (Eq.~\eqref{eq:bce_grad}). Memory receives downstream gradients without an independent auxiliary loss (Eq.~\eqref{eq:mem_grad}). Freezing Phase~A also preserves the score distribution on which $(\tau_+,\tau_-)$ were calibrated, since refinement losses cannot update the stopped localization path (Eq.~\eqref{eq:loc_zero_grad}).

First, for action selection within the feasible set $\mathcal{F}_t(g)$, a temperature-scaled softmin over action risks yields
\begin{equation}
\begin{aligned}
\pi_a&=\frac{\exp(-R_a/T_s)}{\sum_{b\in\mathcal F_t(g)}\exp(-R_b/T_s)},\\
\mathbf a_g^{\mathrm{ST}}&=\operatorname{onehot}\big(a_t^*(g)\big)
+\boldsymbol\pi-\operatorname{sg}(\boldsymbol\pi),
\end{aligned}
\label{eq:action_st}
\end{equation}
whose forward value equals the discrete one-hot action and whose backward derivative for a fixed feasible set is $\partial\pi_a/\partial R_b=-T_s^{-1}\pi_a(\mathbf{1}[a=b]-\pi_b)$, routing gradients through the executed risk comparison.

Second, because the binary increment $\Delta_t(g)$ in Eq.~\eqref{eq:delta_inc} depends on $\rho_g$ only through the indicator $b_g$, each executed revision carries a sparse straight-through gradient from its underlying error probability:
\begin{equation}
\begin{aligned}
\widetilde\Delta_t(g)(p)={}&a^{\mathrm{ST}}_{g,\mathsf R}\big(1-2M_t(p)\big)\\
&{}\times\big[b_g(p)+\rho_g(p)-\operatorname{sg}(\rho_g(p))\big],\\
\Delta_t^{\mathrm{ST}}(g)={}&\Delta_t(g)+\widetilde\Delta_t(g)\\
&{}-\operatorname{sg}\big(\widetilde\Delta_t(g)\big),
\end{aligned}
\label{eq:mask_st}
\end{equation}
assembling
\begin{equation*}
\begin{aligned}
M^{\mathrm{ST}}_{t+1} ={}& M_{t+1} \\
&{}+\sum_{\tau=0}^{t}\sum_{g\in\mathcal{G}_{\tau}}
\operatorname{Scatter}_{\omega(g)}\!\left(
\Delta^{\mathrm{ST}}_{\tau}(g)-\Delta_{\tau}(g)\right),
\end{aligned}
\end{equation*}
whose forward value matches $M_{t+1}$ exactly while preserving gradient paths to all prior revisions. Subsequent levels read the mask via
\begin{equation*}
\begin{aligned}
M_t^{\mathrm{view}} ={}& \mathscr{S}(M_t) \\
&{}+\sum_j\mathscr{W}\!\left(
\Delta^{\mathrm{ST}}_j-\Delta_j;\omega_j\right)
\end{aligned}
\end{equation*}
in Eq.~\eqref{eq:obs_stack}, allowing downstream losses to reach earlier revisions without leaking soft values into the executed mask.

\subsection{Inference algorithm and risk derivations}
The complete inference procedure preserves the synchronous state semantics of Section~\ref{sec:adjudication}.
\begin{algorithm}[!t]
\caption{Level-consistent sequential three-way refinement}
\label{alg:grcsam}
\begin{algorithmic}[1]
\REQUIRE Image $I$, initial mask $M_0$, pretrained backbone, thresholds $(\tau_+,\tau_-)$, levels $T$
\ENSURE Refined mask $M_{\mathrm{out}}$
\STATE Extract $F_G,F_L,B_{\mathrm{raw}}$ and $\mathbf{g}_0$; compute $s_i^{\pm}$ by Eqs.~\eqref{eq:loc_logits}, \eqref{eq:sparse_router}
\STATE $\mathcal{G}_0\leftarrow\{g_i: s_i^{+}\ge\tau_+\ \lor\ s_i^{-}\ge\tau_-\}$; \textbf{if} $\mathcal{G}_0=\emptyset$ \textbf{return} $M_0$
\STATE $S_0\leftarrow(M_0,\emptyset)$; $M_{\mathrm{out}}\leftarrow M_0$
\FOR{$t=0$ \textbf{to} $T-1$ \textbf{while} $\mathcal{G}_t\neq\emptyset$}
\FOR{each $g\in\mathcal{G}_t$ (reading only $S_t$)}
\STATE Compute $e_g=(a_g,r_g)$ by Eq.~\eqref{eq:evidence_prob} and $\rho_g$ by Eq.~\eqref{eq:pixel_err_prob}
\STATE Compute $R_{\mathsf{A}},R_{\mathsf{R}},R_{\mathsf{D}}$ and $\mathcal{F}_t(g)$; select $a_t^*(g)$ by Eq.~\eqref{eq:decision_rule}; set $\Delta_t(g)$ by Eq.~\eqref{eq:delta_inc}
\ENDFOR
\STATE $M_{t+1}\leftarrow M_t+\sum_{g\in\mathcal{G}_t}\Delta_t(g)$; $M_{\mathrm{out}}\leftarrow M_{t+1}$
\STATE Encode $\mathbf{m}_g$ by Eq.~\eqref{eq:mem_update} for each $g$ with $a_t^*(g)=\mathsf{R}$; update $\mathcal{H}_{t+1}$
\STATE $\mathcal{G}_{t+1}\leftarrow\biguplus_{g\in\mathcal{G}_t}\Phi(g,a_t^*(g))$; update $S_{t+1}=(M_{t+1},\mathcal{H}_{t+1})$
\ENDFOR
\RETURN $M_{\mathrm{out}}$
\end{algorithmic}
\end{algorithm}

For non-degenerate denominators, the closed-form entries of Eq.~\eqref{eq:risk_matrix} are
\begin{equation}
\begin{aligned}
\lambda_{\mathsf A,\mathrm E}&=\frac{n_g}{N}\frac{\sum_p\rho_g c^{\mathrm{keep}}}{\sum_p\rho_g},\\
\lambda_{\mathsf R,\mathrm C}&=\frac{n_g}{N}\frac{\sum_p b_g(1-\rho_g)c^{\mathrm{flip}}}{\sum_p(1-\rho_g)},\\
\lambda_{\mathsf R,\mathrm E}&=\frac{n_g}{N}\frac{\sum_p(1-b_g)\rho_g c^{\mathrm{keep}}}{\sum_p\rho_g}.
\end{aligned}
\label{eq:risk_matrix_entries}
\end{equation}

Applying smoothed binary cross-entropy $P=\varepsilon_p+(1-2\varepsilon_p)s$ directly to a hard binary output yields
\begin{equation}
\frac{\partial\mathcal{L}^{\mathrm{BCE}}}{\partial s_p}=\frac{1-2\varepsilon_p}{N}\,\frac{P(p)-M^*(p)}{P(p)\,(1-P(p))}.
\label{eq:bce_grad}
\end{equation}
On a misclassified hard pixel ($s_p=0, M^*(p)=1$), $P=\varepsilon_p$ produces a gradient magnitude of order $1/(N\varepsilon_p)$ independent of evidence confidence. This motivates supervising the continuous post-flip foreground posterior inside each executed revision support, as defined in Eq.~\eqref{eq:train_mask}.

Refinement memory requires no separate auxiliary loss: its parameters learn end-to-end through downstream evidence and mask losses along
\begin{equation}
\frac{\partial\mathcal{L}}{\partial\mathbf{m}_j}=\sum_{t'>t_j}\sum_{g'\in\mathcal{G}_{t'}}\frac{\partial\mathcal{L}}{\partial e_{g'}}\frac{\partial e_{g'}}{\partial K_{g'}}\frac{\partial K_{g'}}{\partial\mathbf{m}_j},
\label{eq:mem_grad}
\end{equation}

where $\partial K_{g'}/\partial\mathbf{m}_j$ aggregates both the direct local-delta term (for $W_{g'}\cap\omega_j\neq\emptyset$) and the indirect path through the global summary $\Sigma_{t'}$ in Eqs.~\eqref{eq:summary}--\eqref{eq:mem_read}, as the memory-attention operators remain differentiable with respect to their inputs.

\section{Paired Statistical Tests and Bootstrap Diagnostics}
\label{sec:supp_paired}

Table~\ref{tab:supp_paired} reports fixed-checkpoint paired comparisons (GrC-SAM2 minus baseline) on COCO2017 ($\lambda=2\times10^{-5}$) and VOC 2012 (FT, $\lambda=5\times10^{-5}$), with $512$ matched instance IDs per comparison. Mean differences and $95\%$ paired percentile-bootstrap intervals use $10{,}000$ resamples and seed $42$; two-sided Wilcoxon signed-rank $p$-values are unadjusted. The signed-rank test concerns ranked paired differences, whereas the interval concerns their mean, so they can disagree under asymmetric differences. For HQ-SAM2-init\_box, both mean intervals cross zero although signed-rank tests are significant (COCO $p=0.0076$; VOC $p=8.5\times10^{-5}$). For VOC SAMRefiner++, the mean interval is entirely negative ($[-1.334,-0.146]\text{pp}$) while the signed-rank result is nonsignificant ($p=0.069$). These tests answer different questions and are reported together.

\begin{table*}[!t]
	\centering
	\footnotesize
	\caption{Fixed-checkpoint paired IoU differences (GrC-SAM2 minus baseline), $N=512$ per comparison. Bootstrap intervals use $10{,}000$ paired resamples, seed $42$. Wilcoxon $p$-values are unadjusted for multiple comparisons.}
	\label{tab:supp_paired}
	\setlength{\tabcolsep}{6pt}
	\begin{adjustbox}{max width=\linewidth}

	\begin{tabular}{llrrr}
\toprule
Dataset & Baseline & Mean diff (pp) & 95\% bootstrap CI (pp) & Wilcoxon $p$ \\
\midrule
COCO2017 & $B_0$ & +0.631 & $[0.408,\;0.881]$ & $3.9\times10^{-11}$ \\
COCO2017 & HQ-SAM2-init\_box & +0.187 & $[-0.490,\;0.854]$ & $0.0076$ \\
COCO2017 & SAM~2.1-MultiPass & +0.667 & $[0.243,\;1.103]$ & $2.4\times10^{-5}$ \\
COCO2017 & SAMRefiner & +0.958 & $[0.535,\;1.395]$ & $1.7\times10^{-6}$ \\
COCO2017 & SAMRefiner++ & +1.188 & $[0.759,\;1.649]$ & $8.5\times10^{-6}$ \\
COCO2017 & CascadePSP & +2.098 & $[1.651,\;2.578]$ & $7.7\times10^{-21}$ \\
COCO2017 & SAM-init\_box & +1.681 & $[0.852,\;2.521]$ & $8.4\times10^{-7}$ \\
\midrule
VOC 2012 (FT) & $B_0$ & +1.946 & $[1.488,\;2.412]$ & $3.9\times10^{-30}$ \\
VOC 2012 (FT) & HQ-SAM2-init\_box & +0.206 & $[-0.518,\;0.871]$ & $8.5\times10^{-5}$ \\
VOC 2012 (FT) & SAM~2.1-MultiPass & +1.430 & $[0.827,\;2.025]$ & $1.2\times10^{-13}$ \\
VOC 2012 (FT) & SAMRefiner & $-0.718$ & $[-1.312,\;-0.136]$ & $0.014$ \\
VOC 2012 (FT) & SAMRefiner++ & $-0.739$ & $[-1.334,\;-0.146]$ & $0.069$ \\
VOC 2012 (FT) & CascadePSP & +2.313 & $[1.858,\;2.774]$ & $2.8\times10^{-26}$ \\
VOC 2012 (FT) & SAM-init\_box & +0.159 & $[-0.903,\;1.181]$ & $0.88$ \\
VOC 2012 (FT) & GrC-SAM2 (zero-shot) & +2.164 & $[1.813,\;2.530]$ & $1.7\times10^{-42}$ \\
\bottomrule
\end{tabular}

	\end{adjustbox}
\end{table*}

\section{Decision-Shift Sweep and Pixelwise Reliability Analysis}
\label{sec:supp_lever_c}

Table~\ref{tab:supp_lever_c} lists six settings on the same $128$ COCO instances with the fixed checkpoint at $\lambda=10^{-5}$. The coupled settings vary $c_{\mathrm{FN}}/c_{\mathrm{FP}}$ at zero bias; the decoupled settings shift ADD and REMOVE logits independently. The inference settings, signed pixel edits, quality, and native-child workload are all reported, including adverse changes. All six settings use the recorded workload price $\lambda_{\rm cu}=10^{-5}$.

\begin{table*}[!t]
	\centering
	\footnotesize
	\renewcommand{\arraystretch}{1.15}
	\caption{Coupled FN/FP costs and decoupled logit offsets on the exact common $128$-instance COCO slice, fixed checkpoint, $\lambda=10^{-5}$. Deltas are relative to $M_0$. Native $64^2$ child crops use $B=16$.}
	\label{tab:supp_lever_c}
	\setlength{\tabcolsep}{4pt}
	\begin{adjustbox}{max width=\linewidth}

	\begin{tabular}{lrrrrrrrr}
\toprule
\multicolumn{9}{l}{\emph{(a) Quality metrics}} \\
\midrule
Setting & $c_{\rm FN}/c_{\rm FP}$ & ADD bias & REM bias & Final IoU (\%) & $\Delta$Mean (pp) & $\Delta$Micro (pp) & $\Delta$B-IoU (pp) & PSR / Deg (\%) \\
\midrule
\texttt{fn1\_fp1} & 1.0 & 0.000 & 0.000 & 82.383 & +0.930 & +4.220 & +0.550 & 53.9 / 34.4 \\
\texttt{fn1.5\_fp1} & 1.5 & 0.000 & 0.000 & 82.327 & +0.873 & +4.286 & +0.414 & 47.7 / 40.6 \\
\texttt{fn2\_fp1} & 2.0 & 0.000 & 0.000 & 82.153 & +0.700 & +4.223 & +0.126 & 43.0 / 43.8 \\
\texttt{add0.50\_rem0.75} & 1.0 & 0.000 & $-1.099$ & 82.388 & +0.935 & +4.368 & +0.750 & 48.4 / 29.7 \\
\texttt{add0.50\_rem0.90} & 1.0 & 0.000 & $-2.197$ & 82.373 & +0.920 & +4.396 & +0.710 & 45.3 / 25.8 \\
\texttt{add0.55\_rem0.90} & 1.0 & $-0.201$ & $-2.197$ & 82.347 & +0.894 & +4.300 & +0.764 & 46.9 / 21.9 \\
\midrule
\multicolumn{9}{l}{\emph{(b) Signed pixel edits and computational overhead}} \\
\midrule
Setting &  & Net ADD (px) & Net REM (px) & Child Enc. & Delta Enc. & Avg ms & Peak MB &  \\
\midrule
\texttt{fn1\_fp1} &  & +79,786 & $-3,092$ & 1,384 & 2,319 & 651.4 & 2,016.2 &  \\
\texttt{fn1.5\_fp1} &  & +75,954 & $-1,724$ & 1,836 & 2,893 & 742.2 & 2,103.2 &  \\
\texttt{fn2\_fp1} &  & +71,387 & $-1,241$ & 2,212 & 3,128 & 699.9 & 2,144.4 &  \\
\texttt{add0.50\_rem0.75} &  & +79,765 & $-829$ & 1,208 & 2,180 & 608.1 & 1,971.0 &  \\
\texttt{add0.50\_rem0.90} &  & +79,623 & $-262$ & 1,148 & 2,103 & 612.0 & 1,950.8 &  \\
\texttt{add0.55\_rem0.90} &  & +78,950 & $-271$ & 1,140 & 1,828 & 605.0 & 1,958.6 &  \\
\midrule
\multicolumn{9}{l}{(c) Pixelwise reliability on identical raw-policy supports (15 bins)} \\
ADD\_raw & ECE & 0.0632 & Brier & 0.1361 & Pixels & 888,053 &  &  \\
REM\_raw & ECE & 0.1014 & Brier & 0.1506 & Pixels & 517,696 &  &  \\
REM\_offset\_-2.197 & ECE & 0.1613 & Brier & 0.1694 & Pixels & 517,696 &  &  \\
\bottomrule
\end{tabular}

	\end{adjustbox}
\end{table*}

\begin{figure*}[!t]
	\centering
	\includegraphics[width=0.54\textwidth]{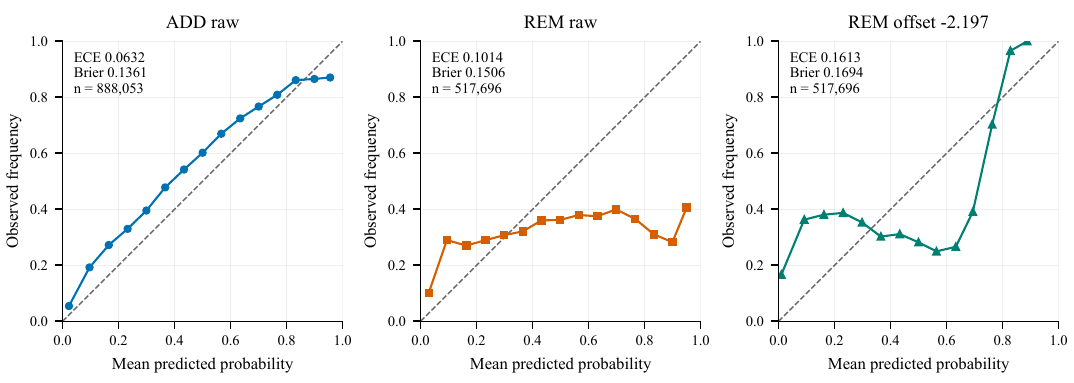}
	\caption{Pixelwise reliability on the fixed raw-policy rollout of the same $128$ COCO instances, using $15$ equal-width bins. REMOVE shifting is evaluated offline on identical valid supports; empty bins are omitted from curves. ECE and Brier values are shown in each panel.}
	\label{fig:supp_ece}
\end{figure*}

Fig.~\ref{fig:supp_ece} aggregates all valid directional supports ($\mathcal{P}_g^+$ and $\mathcal{P}_g^-$, $5{,}856$ records across the $128$ COCO instances) from the fixed raw-policy rollout at $\lambda=10^{-5}$. Because pixels within a granule are correlated, these are pooled descriptive diagnostics. Raising coupled $c_{\mathrm{FN}}/c_{\mathrm{FP}}$ from $1.0$ to $2.0$ worsens degradation ($34.4\%\to43.8\%$) and raises child encodings ($1{,}384\to2{,}212$), whereas the decoupled $-2.197$ removal offset suppresses false-alarm deletions (Net REM $-3{,}092\to-262$\,px, degradation $25.8\%$, $1{,}148$ child encodings) at nearly unchanged Mean IoU gain ($+0.930\to+0.920$\,pp). Offline shifting on identical REMOVE supports raises ECE from $0.1014$ to $0.1613$ (Brier $0.1506\to0.1694$), confirming an operating-point shift rather than improved symmetric calibration (Table~\ref{tab:supp_lever_c}).

\section{Complete Deferral-Cost Sweep and PASCAL VOC 2012 Fine-Tuning Dynamics}
\label{sec:supp_lambda}

Table~\ref{tab:supp_lambda} gives the current residual-risk cost sweeps, separating datasets and their matched no-deferral references. At $\lambda\geq5\times10^{-5}$ COCO matches $B_2$; BIG FT also matches $B_2$ at $5\times10^{-5}$. VOC retains a small active frontier at $5\times10^{-5}$ and matches $B_2$ at $10^{-4}$.

\begin{table*}[!t]
\centering
\footnotesize
\caption{Residual-risk controller cost sweep on COCO ($N=512$), BIG FT ($N=100$), and VOC FT ($N=512$). COCO/BIG use removal offset $-2.197$; VOC uses $0.0$. Boundary changes are relative to $M_0$. Each row uses its matched fixed checkpoint and operating point.}
\label{tab:supp_lambda}
\setlength{\tabcolsep}{5pt}
\begin{adjustbox}{max width=\linewidth}
\begin{tabular}{llrrrrr}
\toprule
Dataset & $\lambda$ / reference & Final IoU & $\Delta$B-IoU (pp) & Child Enc. & GFLOPs & Defer (\%) \\
\midrule
COCO & $B_2$ & 0.81334 & +0.537 & 0 & 1,896.7 & 0.00 \\
COCO & $10^{-5}$ & 0.81378 & +0.503 & 2,804 & 1,917.9 & 3.92 \\
COCO & $2\times10^{-5}$ & 0.81350 & +0.531 & 836 & 1,903.0 & 1.20 \\
COCO & $5\times10^{-5}$ & 0.81334 & +0.537 & 0 & 1,896.7 & 0.00 \\
COCO & $10^{-4}$ & 0.81334 & +0.537 & 0 & 1,896.7 & 0.00 \\
BIG FT & $B_2$ & 0.77706 & +1.832 & 0 & 1,896.7 & 0.00 \\
BIG FT & $10^{-5}$ & 0.78174 & +1.891 & 4,628 & 2,075.9 & 7.81 \\
BIG FT & $2\times10^{-5}$ & 0.77930 & +1.869 & 1,784 & 1,965.8 & 3.03 \\
BIG FT & $5\times10^{-5}$ & 0.77706 & +1.832 & 0 & 1,896.7 & 0.00 \\
VOC FT & $B_2$ & 0.79931 & +2.329 & 0 & 1,896.7 & 0.00 \\
VOC FT & $10^{-5}$ & 0.79671 & +1.686 & 29,120 & 2,116.9 & 14.78 \\
VOC FT & $2\times10^{-5}$ & 0.79898 & +2.038 & 8,932 & 1,964.3 & 6.56 \\
VOC FT & $5\times10^{-5}$ & 0.79932 & +2.322 & 212 & 1,898.3 & 0.16 \\
VOC FT & $10^{-4}$ & 0.79931 & +2.329 & 0 & 1,896.7 & 0.00 \\
\bottomrule
\end{tabular}
\end{adjustbox}
\end{table*}

Across the recorded $3$-epoch PASCAL VOC 2012 fine-tuning run ($\lambda=5\times10^{-5}$, zero removal offset), validation Mean IoU progresses as $0.796372$ (Epoch~1), $0.799318$ (Epoch~2), and $0.798643$ (Epoch~3), with child encodings $24\to212\to112$. Epoch~2 supplies the fixed VOC checkpoint; the slight Epoch~3 decline is retained. Zero-shot evaluation of the COCO checkpoint uses a different workload price ($\lambda=2\times10^{-5}$) and offset ($-2.197$), so its gap to Epoch~1 reflects both domain adaptation and an operating-point change.

\section{Object-Size Stratification and Per-Instance \texorpdfstring{$\Delta$}{Delta}IoU Distributions}
\label{sec:supp_dist}

\begin{figure*}[!t]
	\centering
	\subfloat[Mean $\Delta$IoU stratified by object area.\label{fig:supp_size}]{\includegraphics[height=0.145\textheight,keepaspectratio]{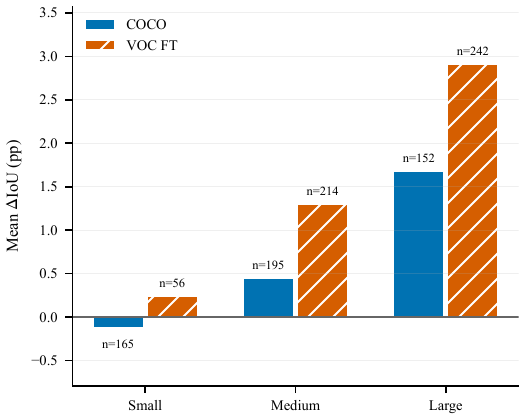}}\qquad\qquad
	\subfloat[Per-instance $\Delta$IoU distributions ($N=512$).\label{fig:supp_diou_dist}]{\includegraphics[height=0.145\textheight,keepaspectratio]{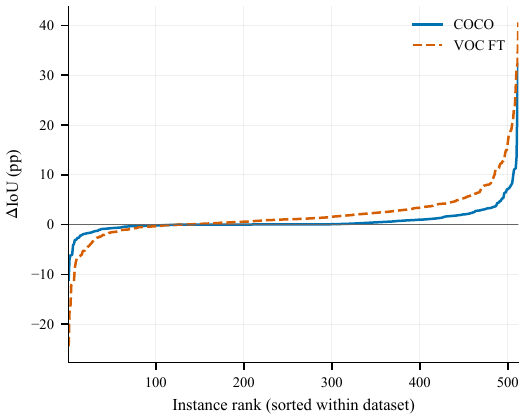}}
	\caption{Fixed-checkpoint diagnostics on all $512$ instances per dataset. (a) Mean gains by native GT area: Small $<1{,}024$, Medium $[1{,}024,9{,}216)$, Large $\geq9{,}216$ pixels. (b) All per-instance changes sorted independently within each dataset; degraded and unchanged instances remain included.}
	\label{fig:supp_size_dist}
\end{figure*}

Fig.~\ref{fig:supp_size_dist} reports size-stratified gains for the fixed COCO ($\lambda=2\times10^{-5}$) and VOC FT ($\lambda=5\times10^{-5}$) checkpoints. Object size is GT foreground area in native pixels: Small $<1{,}024$, Medium $[1{,}024,9{,}216)$, and Large $\geq9{,}216$. COCO yields Small $-0.125\text{pp}$ ($n=165$), Medium $+0.450\text{pp}$ ($n=195$), Large $+1.682\text{pp}$ ($n=152$); VOC FT yields Small $+0.241\text{pp}$ ($n=56$), Medium $+1.302\text{pp}$ ($n=214$), Large $+2.909\text{pp}$ ($n=242$). The sorted distributions include every instance, including unchanged and degraded masks; they show the spread that aggregate means conceal.

\begin{figure*}[!t]
	\centering
	\subfloat[Four-stratum virtual staining (PASCAL VOC 2012, GrC-SAM2~(FT)).\label{fig:stain_voc}]{\includegraphics[width=0.485\textwidth,height=0.315\textheight,keepaspectratio]{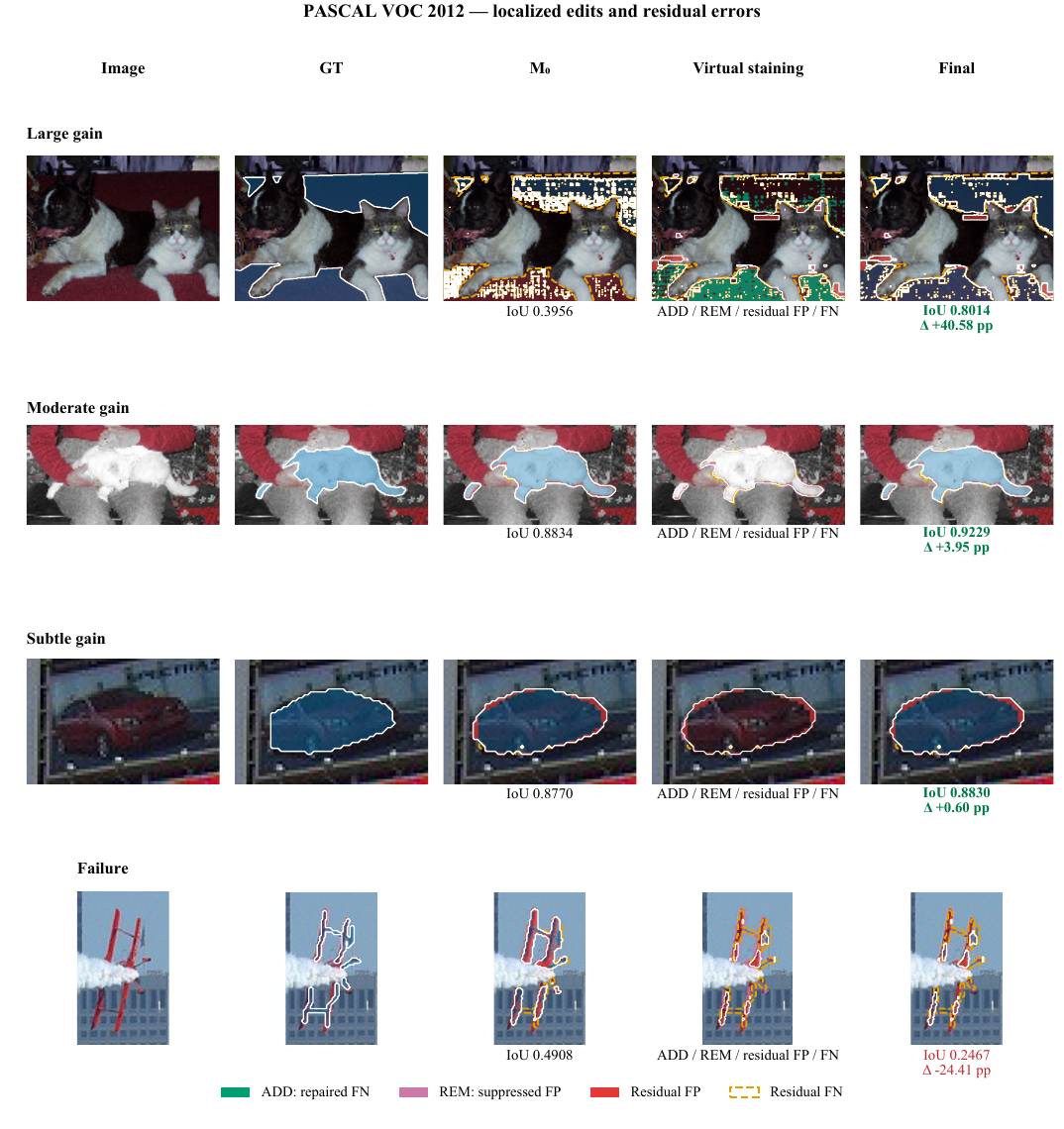}}\hfill
	\subfloat[Real $t=0\to1$ sequential 3WD traces (PASCAL VOC 2012, GrC-SAM2~(FT)).\label{fig:seq_voc}]{\includegraphics[width=0.485\textwidth,height=0.315\textheight,keepaspectratio]{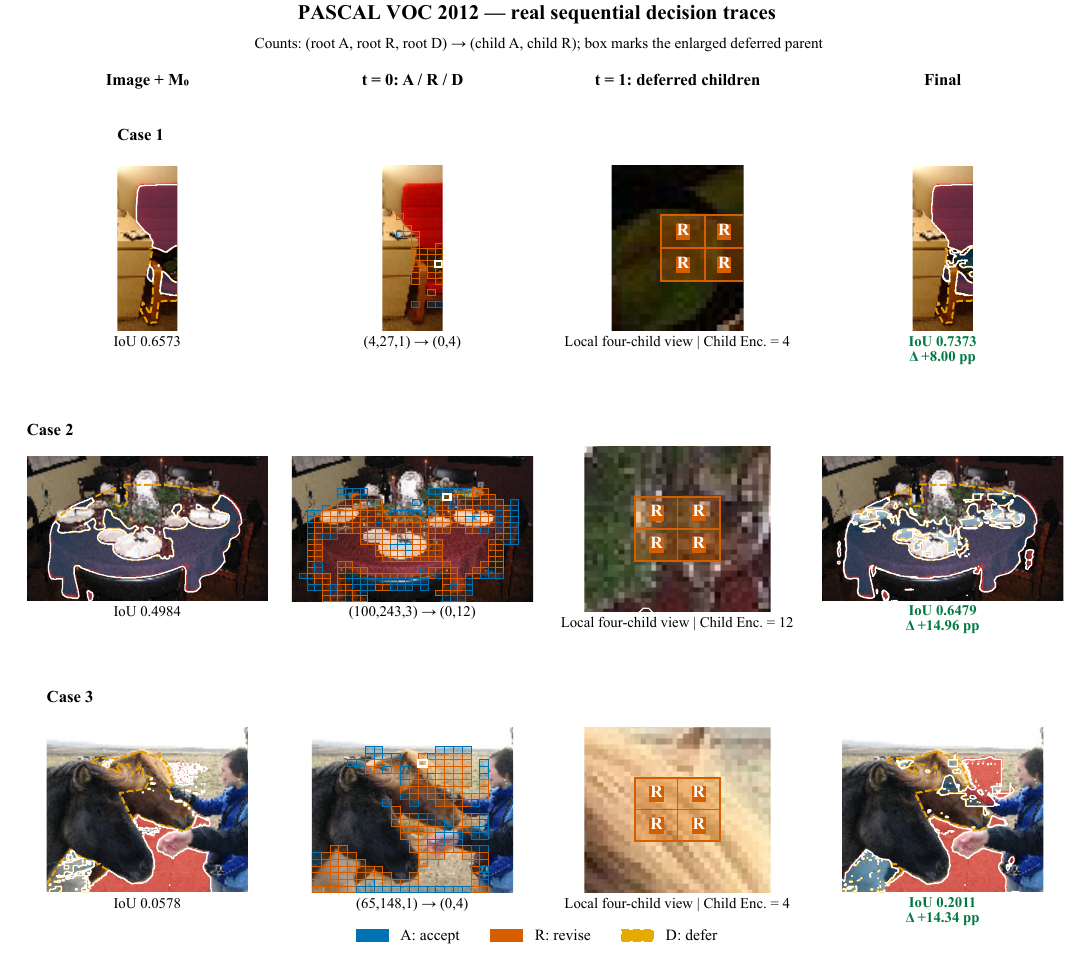}}
	\caption{Additional PASCAL VOC 2012 (GrC-SAM2~(FT)) qualitative diagnostics paired with Main Text Figs.~\ref{fig:virtual_staining} and~\ref{fig:seq_3wd}. (a) Repaired omissions (ADD), suppressed false alarms (REM), and residual errors across four strata. (b) Level $t=0\to1$ accept/revise/defer traces and four-child expansions.}
	\label{fig:supp_voc_qual}
\end{figure*}

\section{Recorded Inference Latency and Execution Protocol}
\label{sec:supp_latency}

Table~\ref{tab:supp_latency} reports the fixed-checkpoint unified timing run measured in one unified inference process: native $64^2$ child detail encoding, $B=16$, FP32, and synchronized per-instance wall-clock times. The measured interval includes model execution and rollout release, excludes input loading and metric computation, and uses all $512$ instances. External baseline timings are retained from their verified caches and explicitly marked as separately recorded; they are not timings from this unified timing run. GFLOPs use the inherited no-child refinement base plus measured per-child compute times the observed mean child count; they are workload estimates, not newly partitioned end-to-end profiles.

\begin{table*}[!t]
	\centering
	\scriptsize
	\caption{Inference latency, peak allocated VRAM, and mean end-to-end GFLOPs. GrC-SAM2 rows are the fixed native $64^2$, $B=16$ unified timing run; external rows are separately recorded cached baseline measurements. GFLOPs for external rows are outside this timing audit.}
	\label{tab:supp_latency}
	\setlength{\tabcolsep}{5pt}
	\begin{adjustbox}{max width=\linewidth}

	\begin{tabular}{llrrrrrl}
\toprule
Dataset & Method & $N$ & Avg ms & Median ms & Peak MB & GFLOPs & Measurement \\
\midrule
COCO2017 & GrC-SAM2 & 512 & 494.4 & 304.6 & 1,718.5 & 1,903.0 & measured native-child run \\
COCO2017 & HQ-SAM2-init\_box & 512 & 123.2 & 120.7 & 1,400.2 & not audited & separate baseline run \\
COCO2017 & SAM~2.1-MultiPass & 512 & 125.0 & 124.2 & 1,453.0 & not audited & separate baseline run \\
COCO2017 & SAMRefiner & 512 & 984.6 & 977.7 & 5,739.6 & not audited & separate baseline run \\
COCO2017 & SAMRefiner++ & 512 & 1,044.1 & 1,069.7 & 5,747.7 & not audited & separate baseline run \\
COCO2017 & CascadePSP & 512 & 202.9 & 193.4 & 4,150.4 & not audited & separate baseline run \\
COCO2017 & SAM-init\_box & 512 & 340.1 & 339.8 & 5,740.2 & not audited & separate baseline run \\
\midrule
VOC 2012 & GrC-SAM2 (zero-shot) & 512 & 727.8 & 485.4 & 1,454.2 & 1,903.4 & measured native-child run \\
VOC 2012 & GrC-SAM2 (FT) & 512 & 690.3 & 482.7 & 1,424.4 & 1,898.3 & measured native-child run \\
VOC 2012 & HQ-SAM2-init\_box & 512 & 122.7 & 121.1 & 1,400.2 & not audited & separate baseline run \\
VOC 2012 & SAM~2.1-MultiPass & 512 & 126.5 & 124.2 & 1,453.0 & not audited & separate baseline run \\
VOC 2012 & SAMRefiner & 512 & 935.9 & 962.2 & 5,739.4 & not audited & separate baseline run \\
VOC 2012 & SAMRefiner++ & 512 & 995.2 & 991.0 & 5,748.6 & not audited & separate baseline run \\
VOC 2012 & CascadePSP & 512 & 203.6 & 192.6 & 4,147.3 & not audited & separate baseline run \\
VOC 2012 & SAM-init\_box & 512 & 336.6 & 336.7 & 5,740.2 & not audited & separate baseline run \\
\bottomrule
\end{tabular}

	\end{adjustbox}
\end{table*}

\begin{table*}[!t]
\centering
\scriptsize
\caption{Inference-only neighbor-triggered frontier expansion on the fixed first-pass masks ($N=512$ per dataset). Deltas are relative to first-pass, not $M_0$; Imp/Deg/Unch counts refer to woken instances. VOC requires zero additional child encodings.}
\label{tab:supp_wake}
\setlength{\tabcolsep}{3pt}
\begin{adjustbox}{max width=\linewidth}
\begin{tabular}{llrrrrrrrrl}
\toprule
Dataset & Rule & Woken inst. & Roots & Extra Enc. & Imp/Deg/Unch & Base IoU & Wake IoU & $\Delta$IoU (pp) & $\Delta$B-IoU (pp) & Net ADD/REM (px) \\
\midrule
COCO & $k=3$ & 76 & 142 & 52 & 37 / 19 / 20 & 0.813778 & 0.813836 & +0.0058 & $-0.0103$ & +3,933 / $-4$ \\
COCO & $k=2$ & 261 & 1,973 & 256 & 117 / 104 / 40 & 0.813778 & 0.813701 & $-0.0078$ & $-0.0541$ & +5,814 / $-27$ \\
VOC & $k=3$ & 93 & 271 & 0 & 58 / 28 / 7 & 0.799318 & 0.799838 & +0.0520 & +0.0305 & +8,319 / +38 \\
VOC & $k=2$ & 192 & 1,493 & 0 & 107 / 62 / 23 & 0.799318 & 0.801034 & +0.1716 & +0.0359 & +22,065 / +93 \\
\bottomrule
\end{tabular}
\end{adjustbox}
\end{table*}

\begin{figure*}[!t]
	\centering
	\includegraphics[width=0.54\textwidth]{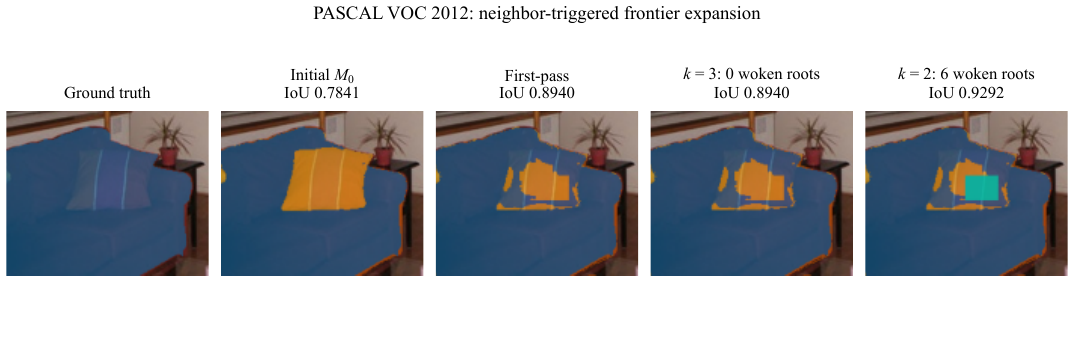}
	\caption{Qualitative verification of neighbor-triggered frontier expansion on a PASCAL VOC 2012 sofa instance (fixed VOC model). Blue marks true positives, orange false positives, amber false negatives, and teal newly recovered true positives relative to first-pass. All panels share a visualization crop containing every GT and predicted foreground pixel. Full-mask IoU is $0.7841$ ($M_0$), $0.8940$ (first-pass), $0.9292$ ($k=2$, 6 woken roots), and $0.8940$ ($k=3$, 0 roots). Masks and IoUs are verified against saved prediction and decision traces.}
	\label{fig:supp_wake}
\end{figure*}

\subsection{Implementation and training protocol}
Table~\ref{tab:datasets} summarizes the image-disjoint splits on COCO2017~\cite{lin2014coco}, PASCAL VOC 2012~\cite{everingham2010pascal}, and high-resolution BIG~\cite{cheng2020cascadepsp}. On COCO2017, Phase~A uses a $512$-instance training subset and a disjoint $256$-image ($275$-instance) calibration subset; Phase~B trains on a $1{,}000$-instance split and evaluates on a disjoint $512$-instance split. VOC fine-tuning (GrC-SAM2~(FT)) trains on a $1{,}000$-instance split and evaluates on a disjoint $512$-instance split. On BIG ($2\text{K--}6\text{K}$ native resolution), validation images split $80/20$ by image into $41$ adaptation and $9$ calibration objects; the $100$ test objects use author-provided DeepLab-SS predicted boxes without test-time GT access. Cross-generator evaluation holds each dataset's controller fixed while replacing $M_0$ (and cached box prompts) with SAM~2.1, SAM-init\_box, MobileSAM-init\_box, or Light-HQ-SAM-init\_box ($\lambda=10^{-5}$, offset $-2.197$ on COCO; $\lambda=5\times10^{-5}$, offset $0.0$ on VOC).

The operator-calibrated work profile uses $0.0622$ encoder CU and $0.9977$ fine-attention/evidence CU relative to $3.653$ GFLOPs/CU, evaluated on Linux/CUDA with an NVIDIA GeForce RTX~4080 SUPER GPU. Main operating points use $c_{\mathrm{FN}}=c_{\mathrm{FP}}=1.0$: COCO at $\lambda=2\times10^{-5}$ with removal offset $-2.197$ ($-\ln 9$), VOC FT at $\lambda=5\times10^{-5}$ with zero offset, and BIG at $\lambda=10^{-5}$ (with matched $B_2$ controls at offsets $-2.197$ and $0.0$). Both trained checkpoints contain $310{,}331$ controller parameters ($35{,}284$ frozen Phase~A; $275{,}047$ trainable Phase~B: $112{,}000$ native child-detail, $256$ depth-embedding, $4{,}225$ residual-risk, $130$ parent-residual, and $158{,}436$ memory/evidence) atop frozen SAM~2.1 Hiera-Large ($224{,}446{,}642$; total $224{,}756{,}973$). Native $64\times64$ child crops stack RGB, $M_t$, and $M_0$ (halo $0.5$, min $2$\,px) and cost $3.87$ GFLOPs/child ($0.227$ detail, $3.56$ frozen fine memory attention at $S=16$, $0.088$ evidence/Haar), batched by $16$. Excluding the frozen backbone and frozen memory attention, pure-controller FP32 compute averages $4.654$ GFLOPs on COCO ($0.500$ Phase~A $+3.287$ root $+0.529$ child $+0.338$ delta-memory) and $7.608$ GFLOPs on VOC FT ($0.500+6.409+0.134+0.565$).

Following Eq.~\eqref{eq:phase_obj}, both phases use AdamW (weight decay $10^{-4}$, gradient clip $1.0$). Phase~A trains for $2{,}560$ updates ($\text{lr}=10^{-4}$) on the $512$-instance COCO subset before calibrating $(\tau_+,\tau_-)$ on the disjoint $256$-image split. With Phase~A frozen, Phase~B trains for $5$ epochs on the $1{,}000$-instance COCO split ($100$-step warmup, cosine decay; differential rates $3\times10^{-4}$ for child detail/depth and $10^{-4}$ elsewhere) using the auxiliary terms in Eqs.~\eqref{eq:rho_supervision} and~\eqref{eq:child_aux} ($3\times$ boundary-weighted child BCE within $\pm3$\,px, detached Smooth-L1 residual-risk loss, and residual-logit $L_2$ regularization). Training applies stochastic teacher-forced deferral on top-$K$ error roots ($M_0\neq M^*$, probability $0.6$, at most $12$/image), strictly disabled at validation/test time. VOC FT fine-tunes Phase~B for $3$ epochs ($50$-step warmup, $2\times10^{-4}/10^{-4}$ differential rates) with Phase~A frozen.

\subsection{Child-Encoder Architecture and Batching Ablation}
\label{sec:supp_child_efficiency}

Table~\ref{tab:supp_child_efficiency} holds the observed fixed-checkpoint child workload fixed and compares full-resolution $1024^2$ backbone crop re-encoding with native $64^2$ detail encoding. Full-resolution compute is an architectural estimate: $1{,}896.7 + (N_{\rm child}/512)\,1{,}826.5$ GFLOPs, using the recorded single-pass SAM~2.1 profile as an explicit full-resolution proxy per crop. The proxy includes mask decoding. Native compute uses $3.8721$ GFLOPs per child. Batching preserves arithmetic count; full-resolution latency and VRAM are unmeasured.

\begin{table}[!t]
	\centering
	\footnotesize
	\caption{Child-Encoder Architecture and Batching Ablation at the observed fixed-checkpoint workload. Full-resolution rows are arithmetic estimates using the $1{,}826.5$-GFLOP single-pass SAM~2.1 profile as a per-crop proxy; only native rows have measured native-child latency. Full-resolution batching preserves estimated FLOPs; accuracy and latency are not measured for these rows.}
	\label{tab:supp_child_efficiency}
	\setlength{\tabcolsep}{3pt}
	\begin{adjustbox}{max width=\linewidth}

	\begin{tabular}{llrrl}
\toprule
Dataset & Child path & Child count & Mean GFLOPs & Latency (ms) \\
\midrule
COCO & Backbone $1024^2$ (serial) & 836 & 4,879.0$^{\dagger}$ & not measured \\
COCO & Backbone $1024^2$ ($B=4$) & 836 & 4,879.0$^{\dagger}$ & not measured \\
COCO & Native $64^2$ ($B=16$) & 836 & 1,903.0 & 494.4 \\
\midrule
VOC FT & Backbone $1024^2$ (serial) & 212 & 2,653.0$^{\dagger}$ & not measured \\
VOC FT & Backbone $1024^2$ ($B=4$) & 212 & 2,653.0$^{\dagger}$ & not measured \\
VOC FT & Native $64^2$ ($B=16$) & 212 & 1,898.3 & 690.3 \\
\bottomrule
\end{tabular}

	\end{adjustbox}
\end{table}

\section{Preliminary Investigation: Neighbor-Triggered Frontier Expansion}
\label{sec:supp_wake}

We evaluate inference-only frontier expansion on the fixed COCO ($\lambda=10^{-5}$) and VOC FT ($\lambda=5\times10^{-5}$) first-pass masks, without retraining. An untouched background-majority root is woken if at least $k\in\{3,2\}$ of its four connected neighbors contain net additions; the same frozen evidence head and risk rule then read $M_1$ once. Table~\ref{tab:supp_wake} reports all $512$ instances per dataset.

Frontier expansion has dataset-dependent trade-offs. COCO $k=3$ adds $0.0058\text{pp}$ Mean IoU but loses $0.0103\text{pp}$ B-IoU; $k=2$ decreases both ($-0.0078$ and $-0.0541\text{pp}$) while using $256$ extra child encodings. VOC gains $0.0520/0.1716\text{pp}$ IoU and $0.0305/0.0359\text{pp}$ B-IoU at $k=3/2$, with zero extra child encodings. For the sofa cushion, $k=2$ wakes six roots and improves IoU from $0.784$ ($M_0$) through $0.894$ (first-pass) to $0.929$; the less permissive $k=3$ wakes none. These results favor learning when to expand the frontier rather than applying the rule uniformly.

\end{document}